\documentclass[a4paper,fleqn]{cas-dc}

\usepackage[authoryear]{natbib}

\usepackage{placeins}  
\usepackage{tikz}
\usetikzlibrary{positioning}
\def\tsc#1{\csdef{#1}{\textsc{\lowercase{#1}}\xspace}}
\tsc{WGM}
\tsc{QE}

\newcommand{\SOD}{\Omega}
\newcommand{\inner}[2]{\langle #1, #2 \rangle}

\newcommand{\median}{\operatorname{median}}
\newcommand{\quantile}{\operatorname{quantile}}

\newcommand{\squant}{\operatorname{softquant}}
\newcommand{\sargquant}{\operatorname{softargquant}}

\newcommand{\sargmin}{\operatorname*{softargmin}}
\newcommand{\smax}{\operatorname{softmax}}
\newcommand{\sargmax}{\operatorname{softargmax}}

\newcommand{\qdm}{\operatorname{QDM}}

\newtheorem{theorem}{Theorem}
\newproof{proof}{Proof}

\begin{document}
\let\WriteBookmarks\relax
\def\floatpagepagefraction{1}
\def\textpagefraction{.001}

\shorttitle{}    

\shortauthors{}  

\title [mode = title]{Robust Aggregation in Arbitrary Spaces via Quantile Distance Minimization}



%

\author[1]{Andreas Nienkötter}[
    orcid=0000-0002-7884-2836,
]  



\ead{nienkoetter@scu.edu.cn}



\affiliation[1]{organization={Institute for Disaster Management and Reconstruction, Sichuan University-Hongkong Polytechnic University},
            city={Chengdu},
            country={China}}

\author[2]{Ang Bian}[
    orcid=0000-0002-7667-9780,
]  
\ead{bian@xhu.edu.cn}

\affiliation[2]{organization={School of Computer and Software Engineering, Xihua University},
            city={Chengdu},
            country={China}}

\author[3]{Xiaoyi Jiang}[
    orcid=0000-0001-7678-9528,
]

\cormark[1]


\ead{xjiang@uni-muenster.de}



\affiliation[3]{organization={Department of Computer Science, University of Münster},
            city={Münster},
            country={Germany}}

\cortext[1]{Corresponding author (\url{xjiang@uni-muenster.de})}



\begin{abstract}
Aggregation is a fundamental concept in science. A universal framework for aggregation is provided by the generalized median. Given a set of objects $O = \{o_1,...,o_n\}$ in a domain $\mathcal{D}$, along with a distance function $\delta : \mathcal{D} \times \mathcal{D} \rightarrow \mathbb{R}_0^+$, the generalized median is an object $\bar{o} \in \mathcal{D}$ that minimizes the sum of distances between $\bar{o}$ and all elements in $O$.
This concept has numerous applications, ranging from computer vision (e.g. single rotation averaging), machine learning (e.g. ensemble classification, consensus clustering), bioinformatics to social sciences. However, a recent study reveals that this framework exhibits non-robust behavior in the presence of outliers. In particular, non-metric distance functions often lead to non-robust aggregation. Even when metric distance functions are used, while robustness from the breakdown point perspective can be achieved, estimation inaccuracies still persist. Thus, there is a need of robust aggregation.
In this paper, we extend the generalized median framework to enable robust aggregation. Instead of minimizing the sum of distances, we propose using the quantile of distances. To enable gradient-based optimization in continuous domains, we introduce a differentiable formulation by employing a soft computation of rank operators. Experiments conducted on three continuous domains (vectors, 3D rotations and a test time augmentation task) and two discrete domains (rankings and clusterings) clearly demonstrate that the proposed framework achieves robust estimation in the presence of outliers, for both metric and non-metric distances with over 50\% outliers. This work helps bridge a gap in the current literature for aggregation in arbitrary spaces.
\end{abstract}


\begin{highlights}
\item Robust rank-based aggregation in arbitrary spaces using quantile distance minimization is introduced. A soft-quantile formulation for efficient optimization of quantile-operators is introduced.
\item Theoretical breakdown points are proven for arbitrary spaces, with considerations for worst-case and practical cases.
\item Results on synthetic and real data of five domains show improved performance compared to classic aggregation approaches in both metric and non-metric cases.
\end{highlights}



\maketitle



\section{Introduction}
\label{sec:introduction}

Aggregation is a fundamental problem in computer science, concerned with combining multiple objects into a single representative output, for example, through averaging or consensus selection. Although aggregation encompasses a broad range of approaches, this work focuses on aggregation in the form of prototype learning, where the objective is to determine a representative prototype from a given set of input objects. It plays an important role in information fusion, where outputs from multiple sources, such as sensors, algorithms, or predictive models, are combined to obtain a consistent and reliable result. Aggregation can be performed at the data level \citep{Storath_2018,Guo2020} or at the result level, where multiple independently computed results are combined. Examples of result-level aggregation include clustering ensembles \citep{Zhang2022}, biclustering ensembles \citep{Yin2018}, rotation averaging \citep{Lee_2024}, and ensemble image segmentation \citep{Ma2021} in computer vision. These applications illustrate the diversity of objects involved in aggregation and its importance in information fusion tasks.

Aggregation methods can broadly be divided into two categories. The first constructs an aggregate algorithmically, typically through predefined aggregation rules or heuristic consensus-building procedures, without explicitly formulating an objective function that the aggregate is intended to minimize. Examples include co-association-based aggregation in ensemble clustering \citep{Fred2005,Jia2024}, several approaches to image segmentation aggregation \citep{Wattuya_2008,Podda_2024}, and scoring-based rules for rank aggregation \citep{Boehmer_2023}. For instance, in \citep{Fred2005,Jia2024} the co-association matrix of each base clustering records how frequently each pair of samples is assigned to the same cluster. The matrices from all base clusterings are then aggregated to form the basis for deriving the consensus clustering. Although some of these informal approaches can be interpreted or reformulated in terms of optimization, they are not necessarily developed from an explicit optimization formulation.
The second category defines the aggregate as the solution to an optimization problem, providing a principled framework for specifying the aggregation criterion and studying its properties. An explicit objective function makes the aggregation criterion transparent and provides a basis for analyzing the resulting estimator, including its robustness properties. Moreover, it offers a systematic starting point for developing computational methods and approximation schemes when the underlying optimization problem is difficult to solve exactly. This is the optimization-based approach we adopt in this work.

Given a set of objects $O = \{o_1,...,o_n\}$ in domain $\mathcal{D}$ with an associated distance function $\delta : \mathcal{D} \times \mathcal{D} \rightarrow \mathbb{R}_0^+$, a common approach to aggregation is to determine the so-called \textit{generalized median (GM)} \citep{Jiang2023}:
\begin{equation}
    \bar{o} = \arg \min_{o \in \mathcal{D}} \sum_{o_i \in O} \delta(o, o_i) \ = \ \arg \min_{o \in \mathcal{D}} \ \SOD_O(o)
\label{eq:GM}
\end{equation}
where $\SOD_O(o)$ is the sum of distances between $o$ and the set $O$. Intuitively, GM represents a formalized notion of averaging. Additionally, it can be interpreted as a specific form of ensemble solution. In several domains with a particular distance function, GM is also known by different names, for example, the Karcher mean in the case of positive definite matrices \citep{lim2012matrix}, or the geometric median in Riemannian manifolds \citep{fletcher2009geometric}.
Note that a related concept is the medoid (or set median), which results from a similar optimization, but with the search space restricted to $O$ instead of the entire domain $\mathcal{D}$.

As a simple example, when dealing with real numbers ($\mathcal{D} = \mathbb{R}$), we encounter well-known statistical concepts. In the case of $\delta(p,q) = (p - q)^2$, where $p, q \in \mathbb{R}$, the GM is simply the arithmetic mean of the given numbers. Switching to a different distance function, $\delta(p,q) = |p - q|$, yields the median. If we restrict the domain to $\mathcal{D} = \mathbb{R}^+$, and use the squared hyperbolic distance $\delta(p,q) = |\log p - \log q|$, the GM becomes $(x_1 x_2 \cdots x_N)^{1/N}$ ($N$: input size), as shown in \citep{Moakher02}. Aggregation within the framework of GM has been extensively studied across a wide range of problem domains, see Section \ref{sec:related_work}.

A recent study \citep{Nienkötter2025} reveals that this framework exhibits non-robust behavior in the presence of outliers. In particular, non-metric distance functions often lead to non-robust aggregation. Even when metric distance functions are used and robustness from the breakdown point perspective can be achieved, yet estimation inaccuracies may still persist. Although \citep{Nienkötter2025} highlighted the issue of lacking robustness, the authors did not provide any solution to address it. To the best of our knowledge, no such solution exists in the current literature. This paper aims to bridge that gap by proposing a rank-based aggregation approach based on quantile minimization.
To show general applicability of our approach in arbitrary spaces, we conduct experiments in three continuous domains (vectors, 1D roations and 3D rotations), and two discrete domains (rankings and clusterings).
The results clearly demonstrate that the proposed method yields robust estimates in the presence of outliers, with superior aggregation results for metric distances with over 50\% outliers, and non-metric squared distances for nearly all fractions of outliers.

The remainder of this paper is structured as follows. First, Section~\ref{sec:related_work} gives an overview of related work. Then, we explore the theoretical foundation of robustness in arbitrary spaces in Section~\ref{sec:theory}. The formulation of quantile-based robust aggregation in arbitrary spaces is shown in Section~\ref{sec:quantile-robust-aggregation}. As quantile computation generally has no closed-form optimization solution, we facilitate efficient optimization in vector-like spaces using a soft formulation of quantile computation as shown in Section~\ref{sec:soft}. Experimental results are shown in Section~\ref{sec:experiments}. The paper is concluded in Section~\ref{sec:conclusion}.

\section{Related Work}
\label{sec:related_work}

Aggregation within the GM framework has been extensively studied across diverse problem domains. Examples include rankings \citep{Boulakia_2011}, phase or orientation data (data smoothing) \citep{Storath_2018,Guo2020}, point sets \citep{Ding14}, 3D rigid structures \citep{Ding_NIPS2013}, 3D rotations \citep{Rotation_Averaging_2013,Lee_2024}, quaternions \citep{Peretroukhin2019}, shapes \citep{Cunha_2019}, image segmentation \citep{Khelifi_2017,Ma2021}, clusterings \citep{Carpineto_2012,Boongoen2018,Li2025}, biclustering \citep{Yin2018}, sequence data (strings) \citep{Mirabal2021}, graphs \citep{jiang2001median,Blumenthal2021}, probability vectors (for ensemble classification) \citep{Lv2022}, anatomical atlas construction \citep{fletcher2009geometric,Xie2013}, averaging on Grassmann manifolds \citep{Chakraborty2021}, and flag manifolds \citep{Mankovich_2023}.

Robust estimators for function fitting are among the key concepts in modern statistics \citep{Maronna2019}. Two main techniques in robust estimation are the least median of squares (LMedS) and M-estimators. LMedS estimates regression parameters by minimizing the median of the squared residuals, rather than the sum, while M-estimators form a general class that down-weight outliers using a bounded influence function. Quantile regression \citep{Puerto2025} is a natural extension of LMedS. In the vector-space setting, the trimmed mean has recently been shown to be an optimal robust estimator of the mean under minimal distributional assumptions \citep{Lugosi2021}. Advanced robust statistics techniques can be found in \citep{Diakonikolas_Book_2023}. Recent development includes median of means \citep{Lecue2020} and MISRE \citep{Yang2021}. Robust estimation has found applications in numerous fields, including computer vision \citep{Stewart_1999,Meer_2021}. Note that these methods are all designed for vector spaces.

In this work, we draw upon the fundamental ideas behind LMedS and quantile regression, and propose quantile distance minimization-based robust aggregation methods for arbitrary spaces. A comparison with M-estimators will be provided later to motivate the methodological choice made in this study.

\section{Theoretical Foundation of Robustness of Aggregation in Arbitrary Spaces}
\label{sec:theory}

This section summarizes relevant theoretical results from \citep{Nienkötter2025} to motivate our work on robust aggregation. The concept of the \textit{finite-sample replacement breakdown point} is central in robust statistics \citep{donoho1983notion,Maronna2019} for function fitting. For GM $\bar{o}$, it can be defined as:
\begin{align}
	\epsilon^* = \min_{1 \leq k \leq n} \left\lbrace \frac{k}{n} : \sup_{Q} \delta(\bar{o},\bar{q}) = \infty \right\rbrace \label{eq:breakdown}
\end{align}
where $\bar{q}$ is the GM of a multi-set $Q$ obtained by replacing $k$ objects in $O$ with arbitrary ones. The breakdown point is thus the minimum ratio of corrupted objects, $k/n$, where $n = |O|$, such that the resulting median $\bar{q}$ can be arbitrarily displaced from the original GM $\bar{o}$. In other words, the computation can tolerate at most a fraction $k/n$ of outliers.
This definition applies only in cases where $\sup_Q \delta(\bar{o}, \bar{q}) = \infty$ exists. For metrics bounded by a constant, no such breakdown point exists, and the estimator is always robust to outliers by definition.

\vspace{2mm}
\noindent {\bf Metric distance function:}
In \citep{Nienkötter2025} it is shown that for an arbitrary space with a metric $\delta$, the breakdown point of the GM is 
$\epsilon^* \geq \lfloor (n+1)/2 \rfloor/n$ with $\lim_{n\rightarrow \infty} \epsilon^* \geq 0.5$.


\vspace{2mm}
\noindent{\bf Non-metric distance function:}
This case is more challenging to address. In \citep{Nienkötter2025}, non-robustness results were specifically demonstrated for the  of $p$-th power of metrics ($\delta^p$, $p\!\geq\! 2$). Particularly, the case $p\!=\!2$ frequently appears in the research literature. Under very weak conditions, it was shown that $\delta^p$ becomes non-metric and the related GM is not robust with a breakdown point of $\epsilon^* = 1/n$ with $\displaystyle\lim_{n\rightarrow \infty} \epsilon^* = 0$.

%
%

\begin{figure}
    \centering
    \hspace*{-3mm}
    \includegraphics[width=0.6\linewidth]{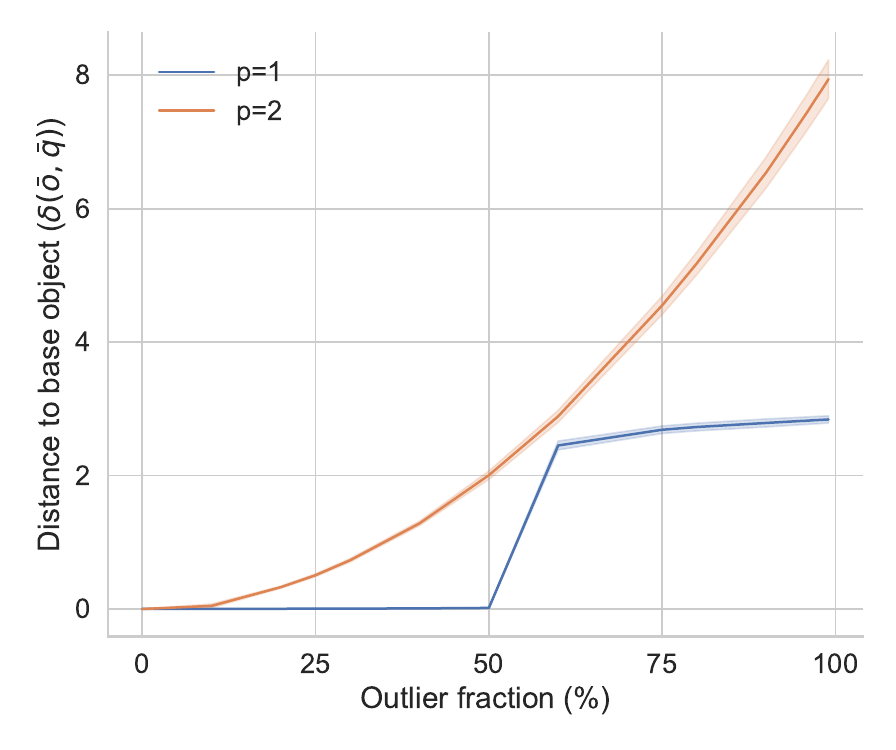}
    \vspace{-1em}
    \caption{Deviation $\delta(\bar{o}, \bar{q})$ of the 3D rotation averaging ($p=1$, blue) and ($p=2$, red) depending on outlier fraction $k$ in a set of $n=21$ 3D rotations.}
    \label{fig:3d-rotations}
\end{figure}

\vspace{2mm}
We repeated an experiment as described in \citep{Nienkötter2025} to illustrate these results. Single rotation averaging is an important task in computer vision applications such as structure from motion or calibration \citep{Rotation_Averaging_2013,Lee_2024}, where multiple 3D rotations are measured and combined to obtain a robust estimate. Given two 3D rotations $R_1$ and $R_2 \in SO(3)$, the distance between them is defined as the smallest rotation angle of the rotation $R_1^T R_2$, i.e. the angle of the rotation that transforms $R_1$ into $R_2$. This distance can be computed by:
\begin{align}
    \delta (R_1, R_2) = \lVert \operatorname{Log}(R_1^T R_2) \rVert_2 \label{eq:angular_distance}
\end{align}
where $\operatorname{Log}: SO(3) \rightarrow \mathbb{R}^3$ is the logarithm map resulting in the angle-axis vector with length smaller than $\pi$, and $\lVert \cdot \rVert_2$ is the Euclidean norm in $\mathbb{R}^3$, see \citep{Rotation_Averaging_2013} for details. The single rotation averaging is computed with:
\begin{align*}
    \bar{R} = \arg \min_{R \in SO(3)} \sum_{R_i \in O} \delta^p(R, R_i) 
\end{align*}
Here, setting $p=1$ yields a metric distance function, whereas $p=2$ produces a non-metric version.

We first randomly selected a base inlier rotation matrix by choosing random rotation angles and constructing the corresponding $3 \times 3$ matrix. Then, we generated $n=21$ rotation matrices by adding normally distributed noise by rotating the base matrix around a random rotation axis by a normally distributed angle. Finally, $k$ of these matrices were replaced with outlier rotation matrices constructed the same way around a base outlier matrix with large distance to the base inlier matrix. From these corrupted sets, we computed the deviation of the averaging rotation for $p=1$ and $p=2$ between the uncorrupted set and the set where $k$ objects were replaced by outliers. This process was repeated 20 times for each value of $k$. The results shown in Figure~\ref{fig:3d-rotations} are averages and clearly demonstrate the lack of robustness of the non-metric distance function. Although metric distance functions can achieve robustness from the breakdown point perspective, estimation inaccuracies may still persist, which will be further explored later. These observations motivate us to develop a robust aggregation method aimed at reducing the remaining inaccuracies present even in the case of metric distance functions.

\section{Quantile Distance Based Robust Aggregation in Arbitrary Spaces}
\label{sec:quantile-robust-aggregation}

In this initial attempt to “robustify” aggregation in arbitrary spaces, we explore the use of classical robust estimation methods.

\subsection{Remarks on M-Estimators}
\label{sec:m-estimator}

In line with M-estimators, the corresponding GM formulation is:
\begin{equation}
    \bar{o} = \arg \min_{o \in \mathcal{D}} \sum_{o_i \in O} \rho(\delta(o, o_i))
\label{eq:m-estimator}
\end{equation}
where $\rho$ is a loss function used to down-weight outliers. This formulation is equivalent to averaging based on the extended distance function $\rho(\delta)$.
The recent work \citep{Lee_2024} on single rotation averaging follows this approach.

We consider the following two cases of the distance function $\delta$:
\begin{itemize}
\item $\delta$ is non-metric: The triangle inequality is the main obstacle to being a metric. Although specialized transformations, such as metric closure (via shortest paths), guarantee the triangle inequality, they often alter or override the original distance values significantly, which prevents their practical use. Given a non-metric $\delta$, the extended distance function $\rho(\delta)$ will generally remain non-metric.
\item $\delta$ is metric: For $\rho(\delta)$ to remain a metric when $\delta$ is a metric, a sufficient set of conditions \citep{Copson_Book_2009} is:
\begin{itemize}
\item $\rho:[0,\infty) \rightarrow [0,\infty)$
\item $\rho(0)=0$, $\rho(t)>0$ for all $t>0$
\item $\rho$ is strictly increasing
\item $\rho$ is subadditive: $\rho(a+b) \leq \rho(a)+\rho(b)$
\end{itemize}
Simple loss functions, such as truncated least unsquared deviations \citep{Lee_2024}, satisfy these conditions. However, many popular loss functions violate them, resulting once again in a non-metric extended distance function $\rho(\delta)$.
\end{itemize}
In both cases, the task in Eq. \eqref{eq:m-estimator} is mostly equivalent to aggregation with a non-metric distance function. Although theoretical results on lacking robustness are currently available only for specific classes of non-metric distance functions (see Section \ref{sec:theory}), it is reasonable to speculate that aggregation with non-metric distance functions generally tends to be less robust. Based on these observations, we propose to apply the principles behind
quantile regression for robust aggregation in this work.

\subsection{The Quantile Distance Minimizer $\qdm_r$}

We extend the generalized median framework to enable robust aggregation. We define the \emph{Quantile Distance Minimizer} as:
\begin{align}
    \qdm_r(O) = \arg \min_{o \in \mathcal{D}} \quantile_r\{\delta(o_i, o) \ | \ o_i \in O\}
\label{eq:quantile}
\end{align}
where $\quantile_r$ is the quantile of a set $X \subset \mathbb{R}$:
\begin{align*}
    F_X(x) &= \frac{\lvert\{x_i \in X: x_i \leq x\}\rvert}{n}\\
    \quantile_r(X) &= \sup\{x \in X : F_X(x) \leq r\}
\end{align*}
In the following we assume that $r \geq 1/n$ so that the supremum exist and at least one object is included in the quantile computation.
In contrast to GM, this method minimizes a specified \emph{quantile} of distances, rather than the \emph{sum} of distances. As a result, outliers beyond the chosen quantile are effectively ignored and do not influence the resulting aggregated object. In practice, the choice of quantile and $r$ should be guided by prior knowledge about potential outliers, possibly including a safety margin. A special case is $\qdm_{0.5}$, i.e. the minimization of the median distance:
\begin{align}
    \qdm_{0.5}(O) = \arg \min_{o \in \mathcal{D}} \median\{\delta(o_i, o) \ | \ o_i \in O\} \nonumber
\label{eq:median}
\end{align}
This case has the advantage of the highest worst-case finite sample breakdown point equal to GM, as shown in the next section.

\subsection{Breakdown Point of $\qdm_r$}
Using the definition of the finite sample breakdown point in (\ref{eq:breakdown}), we show the robustness of $\qdm_r$ in this section. First, Theorem~\ref{theorem:breakdown-point} shows the breakdown point of $\lim_{n\to\infty} \epsilon^* = \min(r, 1-r)$ for $\qdm_r$, with a maximum breakdown point of 0.5 for $\qdm_{0.5}$. Then, Theorem~\ref{theorem:breakdown-point-probabilistic} shows a much higher breakdown point of $\lim_{n\to\infty} \epsilon^* = 1-r$ for $r<0.5$ under reasonable assumptions of data distribution, that is inliers being close together and outliers being spread out.

Using these theorems, one can therefore choose the quantile parameter $r$ based on the expected number of outliers $k$ as $r < (n-k)/n$.

\begin{theorem}[Breakdown point of $\qdm_r$]
     The finite-sample replacement breakdown point of $\qdm_r$ is $\epsilon^* = \frac{\lceil \min(r, 1-r)n\rceil}{n}$ with $\lim_{n \to \infty} \epsilon^* = \min(r, 1-r)$.
\label{theorem:breakdown-point}
\end{theorem}

\begin{proof}
Let $\mathcal{D}$ be an arbitrary space with a metric $\delta$, $O = \{o_1, \dots, o_n\}$ a multi-set in $\mathcal{D}$, and $Q$ the corrupted set where $k$ objects in O were replaced with objects $P = \{p_1, \dots, p_k\}$. Let $X = Q \setminus P$ be the not-replaced part of $O$.
We define 
\begin{align*}
    F_O(t;o) &= \frac{\lvert\{o_i \in O: \delta(o_i, o) \leq t\}\rvert}{n}\\
    q_r(o; O) &= \sup\{t : F_O(t;o) \leq r\}
\end{align*}
$F_O(t;o)$ is the number of objects in $O$ up to distance $t$ from $o$, and $q_r(o; O)$ is the $r$-quantile centered at $o$.

First, we will show upper and lower bounds for the breakdown point in case of $r \geq 0.5$, followed by $r \leq 0.5$.

\vspace{1em}
\noindent\textbf{Case 1:} $r \geq 0.5$.\\
\noindent\emph{Upper bound: We assume $k/n \geq \lceil (1-r) n \rceil / n$.}\\
We choose all $p_i = z$ with $\delta(x_i, z) \to \infty ~\forall~ x_i \in X$. 
Then, since the number of inliers must be $\frac{n-k}{n} < r$ for $k/n \geq \lceil(1-r)n\rceil/n$ to hold, the $r$-quantile centered on any $x_i$ is realized by a point $p_j = z$, thereby leading to $q_r(x_i;Q) = \delta(x_i, p_j) = \delta(x_i, z) \to \infty$.

For $q_r(z; Q)$, we now have two sub-cases:
\begin{enumerate}
    \item If $\frac{k}{n} > r$, then $F_Q(0; z) \geq \frac{k}{n} > r$, therefore $q_r(z; Q) = 0$, and $z$ becomes the minimizer with distance $0$. With $\delta(\bar{o}, z) \to \infty$ the estimator breaks down.
    \item If $\frac{k}{n} < r$, then $F_Q(t; z) < \frac{k}{n} < r$ for all $t < \delta(z, x_i)$ as at least one point must be from the inlier set. Therefore, $q_r(p_i; Q) \geq \delta(z, x_i) \to \infty$ for any $p_i \in P$. Thus, every $q_r(q_i; Q)\to \infty$ for both inliers and outliers, making the minimization arbitrary, and the estimator breaks down.
\end{enumerate}

\noindent\emph{Lower bound: We assume $k/n \leq \lceil(1-r)n\rceil / n - 1$.}\\
From $k/n \leq \lceil (1-r)n\rceil/n-1 \leq 1-r$ follows $r \leq (n-k)/n$, i.e any quantile centered on a point in $O$ is realized by inliers. On the other hand, for $r\geq 0.5$ it is $k/n < 1-r \leq r$, leading to any quantile centered on a point in $P$ being realized by at least one object $x_i$ in $X$. 
For $\delta(p_i, x_i) \to \infty$, $q(p_i; Q) \to \infty$ regardless of which $x_i$ realizes the quantile. On the other hand, $q(x_i; Q) < \infty$. Therefore, $\bar{q} = \qdm_r(Q)$ lies in the inlier cluster, and $\delta(\bar{o},\bar{q}) < \infty$ for any $k/n < 1-r$. The estimator holds for any $k/n \leq \lceil (1-r)n\rceil/n-1 \leq 1-r$.

\vspace{1em}
\noindent\textbf{Case 2:} $r\leq 0.5$.\\
\noindent\emph{Upper bound: We assume $k/n \geq \lceil rn \rceil / n$.}\\
We choose all $p_i$ at position $z$ with $\delta(p_i, z) = 0, \delta(p_i, x_j) \to \infty ~\forall~ p_i \in P, x_i \in X$. Then $F_Q(0,z) = k/n > r$, and consequently $q_r(z; Q) = 0$, achieving the global minimum. For an arbitrary $X$ however it is $q_r(x_i; Q) > 0$.
Therefore, $\bar{q} = z$ minimizes $\qdm_r(Q)$ and with $\delta(\bar{o},z) \rightarrow \infty$ the estimator breaks down.

\noindent\emph{Lower bound: We assume $k/n \leq \lceil rn \rceil /n - 1$.}\\
Then any quantile centered on a point in $P$ includes at least one point in $X$. Therefore, $q_r(p_i;Q) \to \infty$ for $\delta(p_i, x_i) \to \infty$, while any $q_r(x_i;Q) < \infty$ as $\frac{n-k}{n} > r$ and the quantile is realized by an object $x_i \in X$. Therefore, $\bar{q}$ lies in the inlier cluster, leading to $\delta(\bar{o}, \bar{q}) < \infty$.

\vspace{1em}
Combining the breakdown points of case 1 and case 2 therefore leads to the breakdown point $\epsilon^* = \frac{\lceil \min(r, 1-r)n\rceil}{n}$, with the limit $\lim_{n \to \infty} \epsilon^* = \min(r, 1-r)$. Note that in the case $r = 0.5$, both bounds hold, leading to the same breakdown point with limit $0.5$.
\qed
\end{proof}

\begin{figure}
    \includegraphics[width=\linewidth]{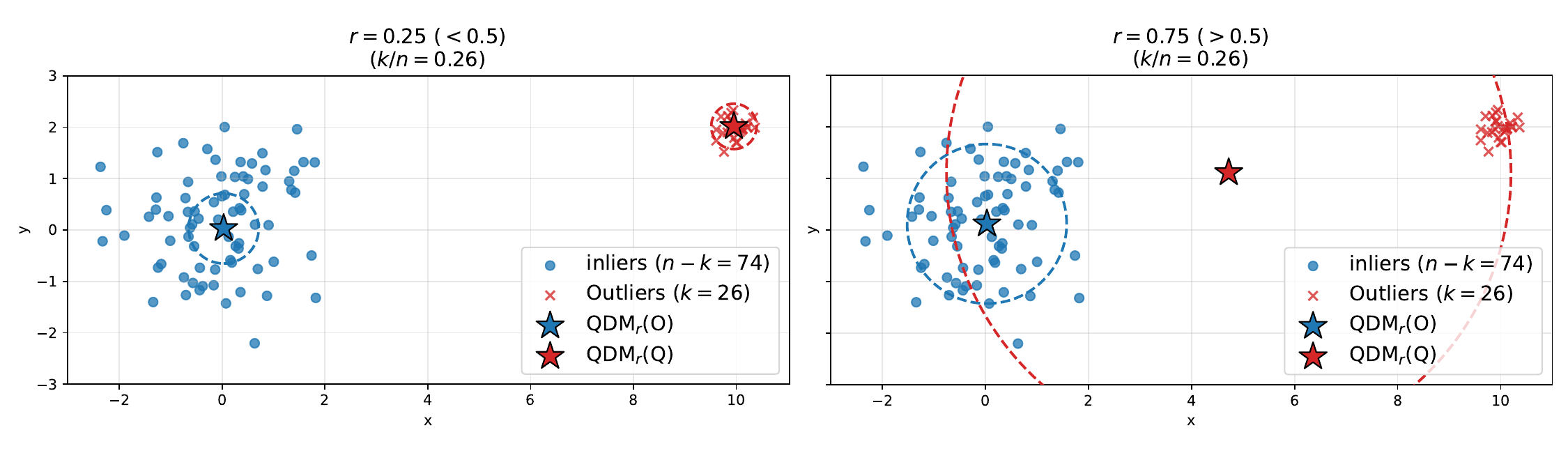}
    \caption{Examples for the two situations of breakdown leading to $\epsilon^* = \min(r, 1-r)$. Left: The more than $r \cdot n$ outliers form a smaller cluster than inliers. Right: Less than $r \cdot n$ inliers remain.}
    \label{fig:breakdown-example}
\end{figure}

Figure \ref{fig:breakdown-example} shows an example configuration in $\mathbb{R}^2$ causing the two cases of breakdown in $\min(r, 1-r)$. Shown are the inlier- and outlier sets with $k=0.26$, as well as the $\qdm_r$ results on both original set and set including outliers. The corresponding radii visualize the quantile distance. On the left, using $r=0.25$, the breakdown point is $\lim_{n \to \infty} \epsilon^* = \min(0.25,1-0.25) = 0.25$, because if more than 25\% of objects are outliers, all outliers can lie centralized at an arbitrarily far location, causing the minimum being realized in the outlier cluster and the breakdown of $\qdm_r$. On the other hand, $r=0.75$ leads to the same breakdown point of $\lim_{n \to \infty} \epsilon^* = \min(0.75,1-0.75) = 0.25$, since if less than 75\% of objects are inliers, the quantile distance is necessarily measured to an outlier as shown on the right, causing breakdown.
This leads to a very conservative breakdown point with a maximum of 0.5 for $r=0.5$. 
However, the first case of all outliers lying centralized at a far away location as in Figure \ref{fig:breakdown-example} (left) is unlikely to happen in practice for typical random outliers. Therefore, this case can be shown to not hold under a few reasonable assumptions of outlier distribution, leading to a better practical breakdown point of $1-r$ for $r<0.5$, as the following theorem shows.

Let the data be $Q = \{x_1, ... x_{n-k}\} \cup \{p_1, \dots, p_k\}$ with the following assumptions:
\begin{itemize}
    \item \textbf{(R1) Inlier concentration}. \\
    There exists $c > 0$ such that with probability $\to 1$, $\delta(o_i, o_j) < c$ for all $o_i, o_j \in O$.
    Intuitively: The probability of all inlier points in $O$ existing in a bounded radius around $\bar{o}$ is high.
    \item \textbf{(R2) Outlier diffusion}. \\
    There exists $\rho > 0$ so that with probability $\to 1$, $\delta(p_i, q_j) > \rho$ for $p_i \in P, q_j \in Q$ for $p_i \neq q_j$.
    Intuitively: The probability of outlier points in $P$ being close to each other or inliers is low.
\end{itemize}
Without these assumptions, the notion of inliers and outliers becomes blurry, as outliers could form tighter clusters as inliers themselves.
Note that the outliers being far from inliers is for convenience, closeness would improve the breakdown point as outliers would be more similar to inliers.

\begin{theorem}[Probabilistic breakdown of $\qdm_r$]
    For $\frac{k}{n} < 1-r$ under assumption (R1)-(R2), the probability of breakdown $Pr(\delta(\bar{o},\bar{q}) > M) \to 0$, for all $M \gg c$, for $\rho \to \infty$
\label{theorem:breakdown-point-probabilistic}
\end{theorem}

Intuitively, the theorem states that the probability of displacement $\delta(\bar{o}, \bar{q})$ being larger than $M$ tends towards 0 for any $M$ much larger than the displacement of inliers, as long as the distance between outliers $\rho$ grows futher. Therefore, the probability of being bounded by $M< \infty$ tends towards 1 and the estimator is robust.

\begin{proof}
The cases $\frac{k}{n} < 1-r < r$ and $k/n < r < 1-r$ are proven for general data by the finite sample breakdown point in Theorem~\ref{theorem:breakdown-point}. Therefore, only the case $r < k/n < 1-r$ is proven.

If $k/n < 1-r$, then the amount of inliers is necessarily $(n-k)/n > r$. Hence
$q_r(\bar{o};Q)\ \le\ c$
with probability $\to 1$ (by (R1)).
On the other hand, for any outlier $p \in P$, the $r$-quantile $q_r(p;Q)$ is
$q_r(p;Q) > \rho$
with probability $\to 1$ (by (R2)).
Therefore, with growing outlier diffusion, i.e. growing $\rho$:
$$q_r(\bar{o};Q) \leq c < \rho \leq q_r(p;Q)$$
and no object in $P$ is a candidate. Therefore $\bar{q}$ lies in the inlier cluster and from (R1) follows
$q_r(\bar{q};Q) \leq c$, in particular
$\delta(\bar{o}, \bar{q}) \leq c$ and
$$Pr(\delta(\bar{o},\bar{q}) > M) \xrightarrow[\rho \to \infty]{} 0$$
for arbitrary $M > c$.
\qed
\end{proof}

Using these Theorems, one can use the expected amount of outliers as a basis for choosing a $r$ with the maximum breakdown point, ensuring the maximum number of inliers being included in the evaluation of $\qdm_r$ while still leading to reasonable results.

\subsection{Optimization: Discrete Spaces}
\label{sec:optimization-discrete}

In such cases, non-gradient-based optimization methods are required. We employ evolutionary algorithms \citep{Badar_Book_2021}, which have proven to be powerful tools for tackling complex discrete optimization problems. Specifically, we utilize the genetic algorithm. 
This algorithm class constructs a population of candidate solutions, and iteratively optimizes them over several generations using pairwise crossover and singular mutation functions to combine and alter solutions of previous generations. By retaining only the best generated solutions in each generation, each further generation will be more likely to contain an optimal solution.
In our case, we use the whole input set as initial population, thereby ensuring a subset of good inlier candidates is present in the initialization.
Details on the chromosome encoding and other implementation aspects will be provided in Section \ref{sec:experiments} for each test case.

\subsection{Optimization: Continuous Spaces}
\label{sec:optimization-continuous}

Since no closed-form solution exists for the complex optimization problem in Eq. \eqref{eq:quantile} iterative gradient-based methods are employed. However, two main challenges arise: non-differentiability and initialization.

\subsubsection{Addressing non-differentiability: Soft r-quantile approximation}
\label{sec:soft}

The quantile operator is generally non-differentiable due to its reliance on order statistics and discontinuous operations such as sorting. To address this, we propose using smooth approximations, specifically soft quantile, as differentiable surrogates. This approximation relies fundamentally on soft variants of the minimum and maximum operations, which have found applications in machine learning and computer vision \citep{Cuturi_2017,Karam_2019,Pham2020}.
Note that the soft formulation is introduced as a computational approximation to hard QDM, enabling the use of gradient-based optimization techniques in continuous domains. The theoretical analysis in this work focuses on hard QDM, while the soft formulation is used as a practical approximation for numerical optimization. Its empirical performance is therefore examined in the experimental section.

In the following, we distinguish between softmax and softargmax. The commonly used softmax in machine learning is, in fact, typically the softargmax, as it computes a vector representing the likelihood that each object is the maximum, rather than the maximum value (softmax) itself.

Given a set $X$ of numbers, the $r$-quantile can be defined as an optimization problem as follows \citep{hyndman1996}:
{\small
\begin{equation*}
    \operatorname{quantile}_r(X) = \arg \min_{q \in X} \left\{ (r-1) \sum_{x_i < q} (x_i - q) + r \sum_{x_i \geq q} (x_i -q) \right\}
\end{equation*}}
Since a member of $X$ that minimizes this equation always exists, we can replace this hard minimization problem with a soft minimization by computing this equation for each member of $X$, followed by the softargmin over all possible results. The separation into sets $x_i < q$ and $x_i \geq q$ can further be realized by a softmax. In particular:
{\scriptsize
\begin{align*}
    \sargquant_r(X) &= \sargmin \left\{(r-1) \sum_{x_i < x_j} (x_i - x_j) \right. \\
       & \phantom{=} \left. {}+ r \sum_{x_i \geq x_j} (x_i - x_j) \ \middle| \ x_j \in X \right\} \\
    &= \sargmin([(1-r) \sum_{x_i \in X} \smax(\{0, x_j - x_i\})\\
        &+ r \sum_{x_i \in X} \smax(\{0, x_i - x_j\}) \ | \ x_i \in X\}) \\
    \sargmin(X) = & \left\{\frac{e^{\frac{-x_i}{T}}}{\sum_{x_j \in X} e^{\frac{-x_j}{T}}} \ \middle| \ x_i \in X\right\} \\
    \smax(X) =& \inner{X}{\sargmax(X)}\\
    \sargmax(X) =& \left\{\frac{e^{\frac{x_i}{T}}}{\sum_{x_j \in X} e^{\frac{x_j}{T}}} \ \middle| \ x_i \in X \right\}
\end{align*}}
where $T$ is a temperature parameter and $\inner{\cdot}{\cdot}$ is the inner product.
Then, the soft $r$-quantile itself can be computed as the inner product between the soft arg quantile and the original set:
\begin{equation}
    \squant_r(X) = \inner{X}{\sargquant_r(X)}
\end{equation}
Note that there are slightly different definitions of the fundamental operation, softargmin. However, all such definitions behave quite similarly.

\subsubsection{Initialization}
\label{sec:initialization}

In the presence of a large number of outliers, it is crucial to select an inlier object for beneficial initialization. We employ the random sampling technique \citep{Stewart_1999}, which is popular for solving LMedS problems. For regression, it randomly samples minimal subsets of data (just enough to fit the model), computes the model parameters, and evaluates the optimization function. For our purpose, we only need to sample singleton subsets, i.e. individual objects from the dataset. The minimum number $M$ of objects to sample in order to ensure that, with probability $P$, at least one randomly selected object is an inlier is:
\begin{align}
    M = \left\lceil \frac{\log(1-P)}{\log(k)} \right\rceil \label{eq:m_probability}
\end{align}
where $k$ is the expected fraction of outliers in the dataset.
For each selected candidate, we then iteratively compute the minimal object $\bar{o}$ and its associated minimum value. Under the assumption that inlier objects exhibit lower variance than outliers, the minimum value associated with $\qdm_r$ will be smaller when the aggregated object lies within the original set. This is because the smaller variance leads to a smaller quantile distance when computed relative to a value inside this set. In our experiments, we set $P=0.99$, corresponding to a 99\% probability that at least one tested starting point lies within the original set. Even for very high outlier fractions, this requires only a moderate number of trials, as shown in Table \ref{tbl:startpoint_search}.

\begin{table}
\caption{Minimum number of required starting points $M$ (Eq. \ref{eq:m_probability}) for selected $P$ and $k$.}
\label{tbl:startpoint_search}
\begin{center}
\begin{tabular}{lccc}
    \hline
    $P$ & $k=0.5$ & $k=0.75$ & $k=0.9$ \\\hline
    0.9 & 4 & 9 & 22 \\
    0.99 & 7 & 17 & 44\\
    0.999 & 10 & 25 & 66\\\hline
\end{tabular}
\end{center}
\end{table}


%
%

\section{Experimental Results}
\label{sec:experiments}

\subsection{Test Cases}
\label{sec:test-cases}

To evaluate the performance of our approach across different domains and distance functions, we conducted experiments on datasets from five domains: three continuous domains (vectors, 1D rotations and 3D rotations) and two discrete domains (rankings and clusterings). Of these, the 1D rotation case includes real data, while the others are synthetic.
For all test cases, we select one common metric distance for minimization. The corresponding non-metric distance is the squared metric $\delta^2$.

\vspace{1mm}
\noindent {\bf Vectors:}
For the vector case, objects were generated in $\mathbb{R}^5$, using the Euclidean distance as the metric and the squared Euclidean distance as the non-metric distance function. Minimization was performed using the BFGS algorithm, a gradient-based optimization method \citep{gill2023recent}.

\vspace{1mm}
\noindent {\bf 3D rotations:}
The 3D rotation set consists of 3D rotations represented as four-dimensional quaternion vectors. As metric and non-metric distances, we used the angular distance (see Eq. \eqref{eq:angular_distance}) and the squared angular distance, respectively. Minimization was performed using Sequential Least Squares Programming \citep{nocedal2006numerical} to handle the constraint that the resulting quaternion vector must have a norm of one, which is required for valid 3D rotations.

\vspace{1mm}
\noindent {\bf Rankings:}
The ranking set consists of rankings of length 10, using the Kendall-Tau distance as the metric and the squared Kendall-Tau distance as the non-metric \citep{Boulakia_2011}. Since this domain is discrete, we employed a genetic algorithm to find the minimizing ranking. Each ranking was represented as a vector of values in the range $[0,1]$, where the order of these values corresponds to the ranking order. The crossover function combined two rankings by randomly replacing a subset of values in the first ranking with values from the second. The mutation function had a 5\% chance to randomly perturb any encoded value by adding normally distributed noise.

\vspace{1mm}
\noindent {\bf Clusterings:}
Finally, the clustering set consists of clusterings encoded as label vectors. Each clustering partitions 40 randomly generated objects into between 1 and 5 clusters. We use the metric partition distance \citep{Gusfield2002} and its squared variant as the non-metric distance function. This distance measures the number of labels that must be changed in one clustering to achieve the same data partitioning as another clustering. Again, a genetic algorithm was used to find the minimizing clustering. For this algorithm, clusterings were represented as label vectors. The crossover function combined two clusterings by replacing a random subset of labels from the first clustering with labels from the second, while the mutation function replaced random labels with new ones at a 2\% probability.

\begin{figure}
    \centering
    \begin{tikzpicture}[
        every node/.style = {inner sep=0pt, rectangle}
    ]
        
        \node[] (nih3t3) {\includegraphics[width=0.8\linewidth]{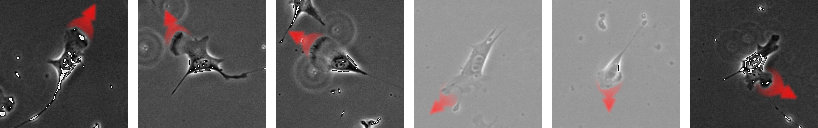}};
        \node[left=1pt of nih3t3] {NIH3T3:};
        
        \node[below=1pt of nih3t3] (u373) {\includegraphics[width=0.8\linewidth]{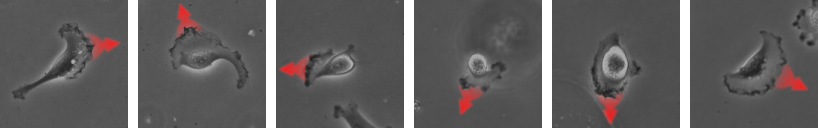}};
        \node[left=1pt of u373] {U373:};
    \end{tikzpicture}
    \caption{Example cell images from two real datasets used for single-image cell migration direction estimation with test-time augmentation. The ground-truth migration direction is indicated by the red arrow.}
    \label{fig:tta_cells}
\end{figure}

\vspace{1mm}
\noindent {\bf Real data case: test-time augmentation in single-image motion direction estimation of cells.}
Test-time augmentation (TTA) \citep{Shanmugam2021,Dang2026} is a technique in which multiple predictions are aggregated, each generated from a single model by pertubing the input in various ways. In the given case, the motion direction of cells is estimated by a model from a single image, with multiple predictions being generated by random rotation of the input image. Example images are shown in Figure~\ref{fig:tta_cells} for the two cell image datasets NIH3T3 and U373, with the true motion direction shown as a red arrow.
For each of the 1381 and 2141 images in total in the respective datasets, 13 augmented samples were generated by random rotation of the input image, resulting in 14 heading direction predictions by a prediction model in total. The final motion direction is aggregated by combining the 14 generated predictions after correcting the augmented samples for the augmented rotation. 
As distance, the angular distance is used, i.e. the smallest angle between two rotations.
Additional details on the datasets and prediction model can be found in \citep{bruns2025singleimageestimationcell}.
Minimization was done using the BFGS algorithm as in the vector case, with the resulting angle being normalized in the interval $[0, 360)$.

\subsection{Experimental Setting}

This section describes the optimization settings used to compute the aggregation results in the experiments. The optimization procedure depends on the underlying representation space, as continuous and discrete domains require different methods.
For a fair comparison, the same parameters were used for $\qdm_r$ and all optimization in comparison methods. All methods were implemented in python 3.14.

\vspace{1mm}
\noindent\textbf{Continuous domains:} For vector and rotation aggregation, we employed gradient-based optimization methods as described in Section~\ref{sec:optimization-continuous}. Specifically, BFGS was used for vector and 1D rotation aggregation, while SLSQP was used for 3D rotations to enforce the unit-norm constraint of quaternion representations.
The minimization was performed using scipy version 1.17. using default parameters, with the exception of a maximum of 100 iterations, and early stopping if the result or gradient norm does not change by more than $1^{-10}$. Using the heuristic initialization shown in Section~\ref{sec:initialization}, the number of tested starting objects ranged from 1 for 0\% outliers to 228 for 98\% outliers. In case of the number of initializations $M$ being larger than the number of objects, all objects were tested as possible start points.

\vspace{1mm}
\noindent\textbf{Discrete domains:} For ranking and clustering aggregation, we employed genetic algorithms as described in Section~\ref{sec:optimization-discrete}. In both cases, the algorithm used a population of 20 over 20 iterations, with keeping the best 5 objects unchanged. Objects were selected for crossover and mutation by probability $e^{-x}$, where $x$ is the minimization objective. The domain-specific chromosome representations and crossover and mutation operators are described in Section~\ref{sec:test-cases}.

\vspace{1mm}
\noindent\textbf{Soft formulation and temperature:} For experiments using soft QDM, we investigated different temperature values to examine their influence on the optimization results. The tested range and the procedure used to select the final temperature are described in Sections~\ref{sec:temperature-synthetic} and \ref{sec:temperature-real}.

\subsection{Results on Synthetic Data}
\label{subsec:results-synthetic}

From an information fusion perspective, the synthetic experiments simulate the aggregation of multiple estimates of an underlying object, some of which may be corrupted by outliers. The original object serves as the reference, while the generated inliers and outliers represent consistent and unreliable estimates, respectively. By progressively increasing the proportion of outliers, we evaluate the ability of different aggregation methods to recover a reliable fused result under increasing corruption.

\subsubsection{Data Generation}
For these experiments, we first generated a random base object $\bar{o}$. Using this object, we created a base set $O$ of 100 objects by adding random distortions to $\bar{o}$. Then, an outlier set $P$ was randomly generated with objects having large distance to $\bar{o}$.

Using these two base sets, we generated experimental sets $Q$ by successively replacing a number $m$ original objects from $O$ with outlier objects from $P$, so that $k = \frac{m}{100}$. We report results up to $k=0.98$, as this constitutes the upper limit of only 2 inlier objects remaining.

For each value of $k$ outliers, we computed an aggregated object using $\qdm_r$, employing both metric and non-metric distance functions. The resulting aggregated object is then compared to the original object $\bar{o}$ using the same distance function as absolute displacement error. For each $k$, the error is averaged over 10 repetitions using the median. To facilitate comparison over all outlier ranges, we use the area under the curve of displacement error:
$$\mathcal{A}_{error} = \int_k \median(\delta(\bar{o}, \bar{q})).$$
A resulting error closer to 0 indicates a more accurate estimation -- closer to the original object -- and therefore a stronger robustness against random noise and outliers. As comparison methods, the GM, Median of Means, Huber M-Estimator and Trimmed Mean with varying parameters are included.

\subsubsection{Influence of Temperature}
\label{sec:temperature-synthetic}
As shown in Section \ref{sec:soft}, soft operators typically utilize a temperature parameter $T$ to control the sharpness of the resulting distribution with larger values increasing the uniformity of the results while smaller values increase the concentration of the result on the largest input. To study the influence of this parameter on our results, we tested a wide range of temperature parameters from $0.01$ to $30.0$.

Table~\ref{tab:temperature} shows the median $\mathcal{A}_{error}$ over all $\qdm_r$ and $k$ for the vector and 3D rotation datasets based on temperature. Full results for each $\qdm_r$ and $k$ are shown in Appendix~\ref{appendix:details-temperature}. Note that all distances were normalized so that 0 is two objects being equal, and 1 is the distance of the outlier cluster center in case of unbounded distances (vectors), and the maximum possible distance in case of bounded distances (3D rotations). As can be seen, a temperature of $10$ to $20$ leads to the best overall result in the vectors and 3D rotations dataset for metric distance, and $15.0$ to $30.0$ for the non-metric distance. 

As shown in the detailed results in the appendix, the optimal temperature remains constant for nearly all $r<0.5$.
Interestingly, at $r=0.5$, the result is independent of the temperature for both metric and non-metric distances. This is because in the case of $r=0.5$, $r$ and $1-r$ are equal, reducing the soft-quantile formulation a symmetric sum, leading to a minimization independent of $T$.
For $r>0.5$, small $T$ are preferred. This is due to low temperature parameters equalizing all values, giving higher weight to inliers in the soft-quantile computation, where the quantile normally would select an outlier. By equalizing all values, the soft-quantile here gives higher focus to inliers, leading to an overall better result. However, this does not compute a quantile any more.

In the following, we use $T=15.0$ for the vectors dataset for both metric and non-metric distance, $T=15.0$ for metric 3D rotation, and $T=30.0$ for non-metric 3D rotations as these are the optimal values for $r < 0.5$.

\begin{table*}[ht]
\caption{$A_{error}$ depending on the temperature parameter $T$ in the vectors, 3D rotations, and TTA datasets.}
\label{tab:temperature}
\footnotesize
\begin{tabular}{l|llll|llll}
\toprule
        & \multicolumn{4}{c|}{Metric Distance} & \multicolumn{4}{c}{Non-Metric Distance} \\
    $T$ & vectors                     & 3D rot.                       & nih3t3         & u373           & vectors        & 3D rot.      & nih3t3          & u373 \\
\midrule
0.01    & 0.380                       & 0.024                           & 0.061          & 0.061          & 0.277          & 0.014          & 0.037          & 0.035          \\
0.03    & 0.379                       & 0.023                           & 0.063          & 0.064          & 0.278          & 0.014          & 0.039          & 0.038          \\
0.05    & 0.379                       & 0.023                           & 0.063          & 0.061          & 0.278          & 0.014          & 0.038          & 0.038          \\
0.1     & 0.380                       & 0.023                           & 0.065          & 0.065          & 0.280          & 0.014          & 0.035          & 0.034          \\
0.2     & 0.383                       & 0.022                           & 0.058          & 0.064          & 0.283          & 0.013          & 0.036          & 0.035          \\
0.5     & 0.390                       & 0.022                           & 0.063          & 0.060          & 0.294          & 0.012          & 0.031          & 0.032          \\
1.0     & 0.292                       & 0.019                           & 0.058          & 0.059          & 0.312          & 0.010          & 0.028          & 0.027          \\
2.0     & 0.295                       & 0.017                           & 0.057          & 0.058          & 0.318          & 0.009          & \textbf{0.018} & 0.017          \\
5.0     & 0.071                       & 0.013                           & \textbf{0.054} & \textbf{0.057} & 0.237          & 0.006          & 0.021          & \textbf{0.016} \\
10.0    & \textbf{0.004}              & \textbf{0.011}                  & 0.082          & 0.097          & 0.001          & 0.005          & 0.022          & 0.026          \\
15.0    & \textbf{0.004}              & \textbf{0.011}                  & 0.184          & 0.152          & \textbf{0.000} & 0.005          & 0.039          & 0.034          \\
20.0    & 0.005                       & \textbf{0.011}                  & 0.292          & 0.289          & \textbf{0.000} & 0.005          & 0.045          & 0.032          \\
30.0    & 0.628                       & 0.153                           & 0.379          & 0.334          & \textbf{0.000} & \textbf{0.004} & 0.049          & 0.047          \\
\bottomrule
\end{tabular}
\end{table*}

\subsubsection{Results}

\begin{figure*}[t]
    \centering
    \begin{tikzpicture}
        \node[] (a-vectors) {\includegraphics[width=0.99\textwidth]{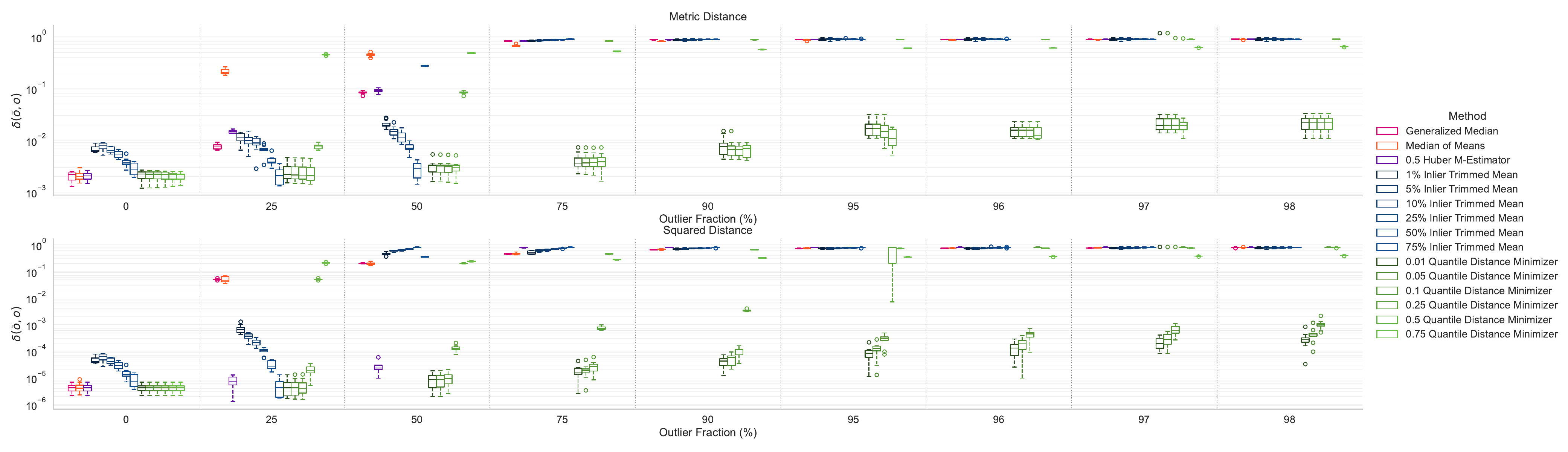}};
        \node[below=0cm of a-vectors] (a) {a) Vector dataset.};
        
        \node[below=0cm of a] (b-rotations) {\includegraphics[width=0.99\textwidth]{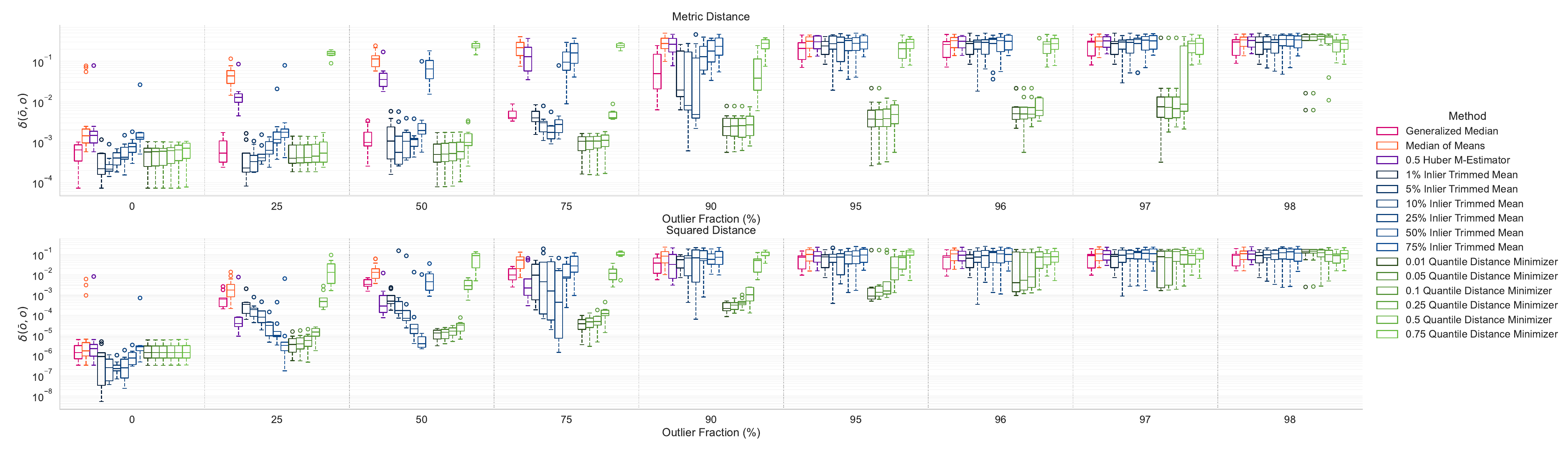}}; 
        \node[below=0cm of b-rotations] (b) {b) 3D rotation dataset.};

        \node[below=0cm of b] (c-ranking) {\includegraphics[width=0.99\textwidth]{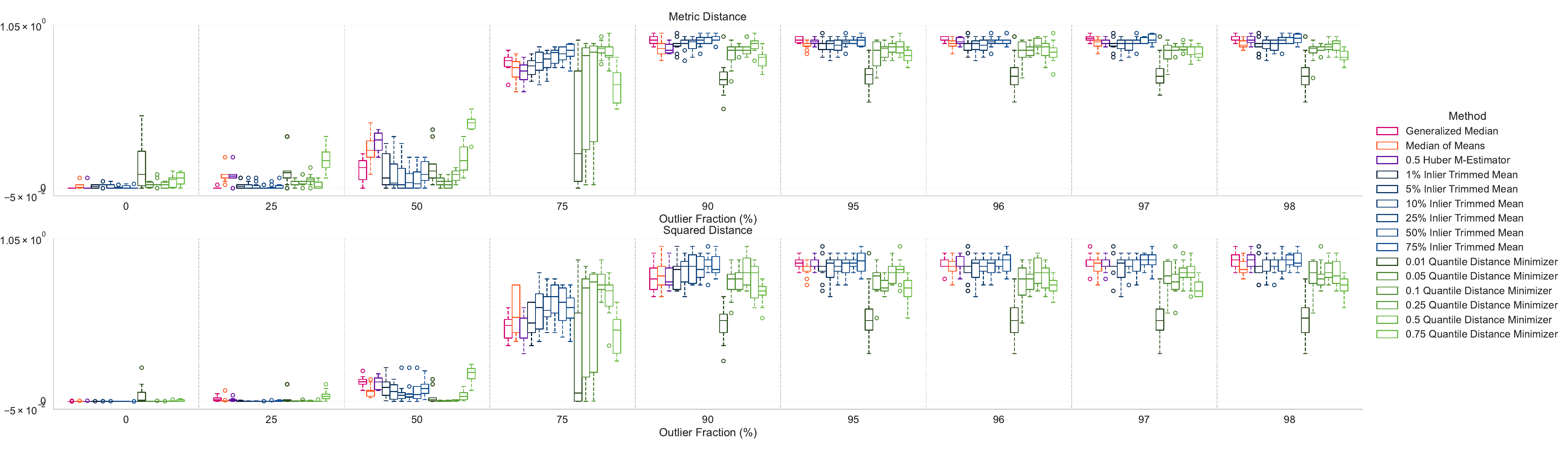}}; 
        \node[below=0cm of c-ranking] (c) {c) Ranking dataset.};
        
        \node[below=0cm of c] (d-clustering) {\includegraphics[width=0.99\textwidth]{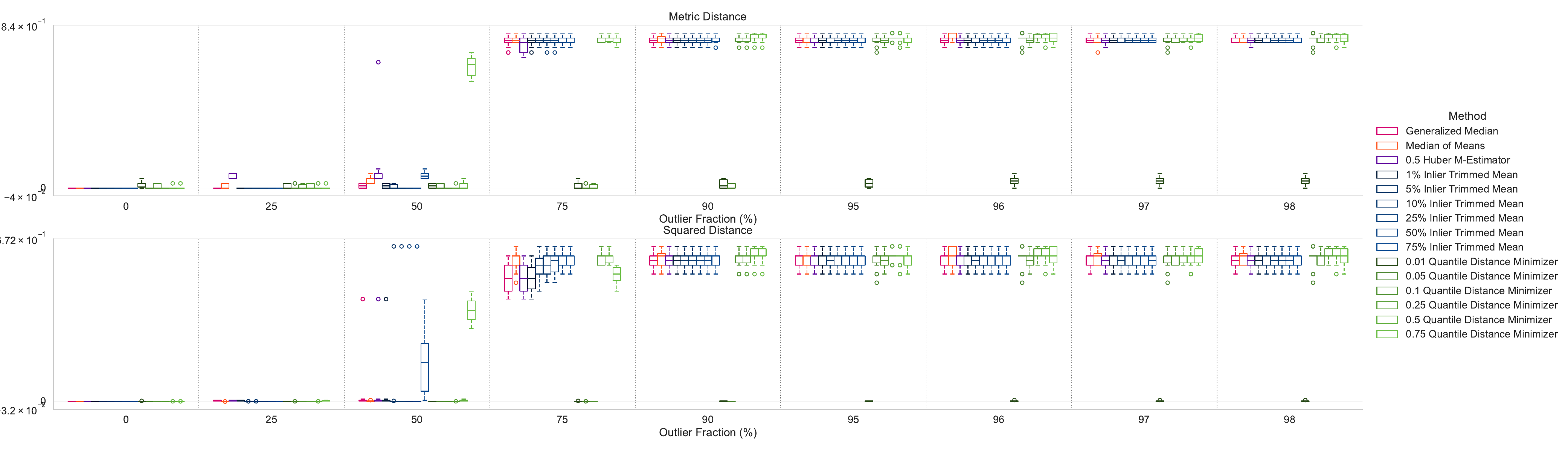}}; 
        \node[below=0cm of d-clustering] (d) {d) Clustering dataset.};
    \end{tikzpicture}
    \caption{Boxplot results for the synthetic datasets.}
    \label{fig:synthetic-results}
\end{figure*}

\begin{table*}[ht]
\caption{$\mathcal{A}_{error}$ results for each dataset and method.}
\label{tab:results-summary}
\scriptsize
\begin{tabular}{l|llllll|llllll}
\toprule
                                 & \multicolumn{6}{c|}{Metric Distance} & \multicolumn{6}{c}{Non-Metric Distance} \\
                                 & vectors                      & 3D rot.                       & rank.       & clust.    & nih3t3         & u373           & vectors        & 3D rot.      & rank.       & clust.    & nih3t3         & u373           \\
\midrule                                                                                                                                                                                                   
Generalized Median                 & 0.382                        & 0.025                           & 0.366          & 0.341          & 0.069          & 0.066          & 0.272          & 0.013          & 0.269          & 0.240          & 0.035          & 0.035          \\
Median of Means                  & 0.445                        & 0.134                           & 0.401          & 0.351          & 0.127          & 0.123          & 0.276          & 0.029          & 0.265          & 0.261          & 0.031          & 0.030          \\
0.5 Huber M-Estimator            & 0.386                        & 0.086                           & 0.394          & 0.358          & 0.067          & 0.061          & 0.352          & 0.010          & 0.270          & 0.240          & 0.020          & 0.020          \\
1\% Inlier Trimmed Mean          & 0.386                        & 0.023                           & 0.334          & 0.341          & 0.074          & 0.064          & 0.313          & 0.012          & 0.273          & 0.240          & 0.038          & 0.034          \\
2\% Inlier Trimmed Mean          & 0.387                        & 0.026                           & 0.335          & 0.344          & 0.070          & 0.066          & 0.340          & 0.014          & 0.278          & 0.253          & 0.036          & 0.034          \\
3\% Inlier Trimmed Mean          & 0.391                        & 0.022                           & 0.335          & 0.343          & 0.068          & 0.064          & 0.349          & 0.010          & 0.291          & 0.254          & 0.037          & 0.036          \\
4\% Inlier Trimmed Mean          & 0.390                        & 0.025                           & 0.338          & 0.343          & 0.070          & 0.065          & 0.354          & 0.013          & 0.288          & 0.254          & 0.036          & 0.035          \\
5\% Inlier Trimmed Mean          & 0.389                        & 0.024                           & 0.336          & 0.345          & 0.072          & 0.064          & 0.358          & 0.013          & 0.290          & 0.259          & 0.036          & 0.036          \\
10\% Inlier Trimmed Mean         & 0.393                        & 0.024                           & 0.322          & 0.346          & 0.069          & 0.064          & 0.372          & 0.012          & 0.280          & 0.259          & 0.034          & 0.033          \\
25\% Inlier Trimmed Mean         & 0.394                        & 0.037                           & 0.328          & 0.346          & 0.067          & 0.063          & 0.394          & 0.013          & 0.299          & 0.263          & 0.027          & 0.028          \\
50\% Inlier Trimmed Mean         & 0.400                        & 0.060                           & 0.333          & 0.347          & 0.068          & 0.067          & 0.423          & 0.014          & 0.297          & 0.267          & 0.024          & 0.022          \\
75\% Inlier Trimmed Mean         & 0.430                        & 0.096                           & 0.352          & 0.354          & 0.082          & 0.080          & 0.364          & 0.021          & 0.286          & 0.271          & 0.023          & 0.023          \\
\midrule                                                                                                                                                                                                                                 
0.01 Quantile Distance Min. & \textbf{0.004}               & \textbf{0.011}                  & \textbf{0.234} & 0.031          & 0.061          & 0.055          & \textbf{0.000} & \textbf{0.004} & \textbf{0.112} & \textbf{0.010} & 0.019          & \textbf{0.017} \\
0.02 Quantile Distance Min. & \textbf{0.004}               & \textbf{0.011}                  & 0.288          & \textbf{0.023} & 0.059          & 0.056          & \textbf{0.000} & \textbf{0.004} & 0.197          & 0.015          & \textbf{0.018} & 0.018          \\
0.03 Quantile Distance Min. & \textbf{0.004}               & \textbf{0.011}                  & 0.257          & 0.030          & 0.059          & 0.054          & \textbf{0.000} & \textbf{0.004} & 0.182          & 0.021          & \textbf{0.018} & \textbf{0.017} \\
0.04 Quantile Distance Min. & \textbf{0.004}               & \textbf{0.011}                  & 0.298          & 0.036          & 0.057          & 0.052          & \textbf{0.000} & \textbf{0.004} & 0.236          & 0.027          & 0.019          & 0.018          \\
0.05 Quantile Distance Min. & \textbf{0.004}               & \textbf{0.011}                  & 0.312          & 0.058          & 0.055          & 0.053          & \textbf{0.000} & \textbf{0.004} & 0.249          & 0.045          & \textbf{0.018} & 0.018          \\
0.1 Quantile Distance Min.  & \textbf{0.004}               & 0.012                           & 0.316          & 0.119          & 0.056          & 0.052          & \textbf{0.000} & 0.005          & 0.254          & 0.089          & 0.020          & 0.019          \\
0.25 Quantile Distance Min. & \textbf{0.004}               & \textbf{0.011}                  & 0.333          & 0.252          & \textbf{0.053} & \textbf{0.051} & 0.061          & 0.005          & 0.263          & 0.195          & 0.024          & 0.023          \\
0.5 Quantile Distance Min.  & 0.382                        & 0.024                           & 0.383          & 0.351          & 0.069          & 0.066          & 0.272          & 0.013          & 0.292          & 0.271          & 0.037          & 0.037          \\
0.75 Quantile Distance Min. & 0.471                        & 0.210                           & 0.446          & 0.502          & 0.212          & 0.209          & 0.241          & 0.067          & 0.266          & 0.342          & 0.050          & 0.049          \\
\bottomrule
\end{tabular}
\end{table*}

Figure~\ref{fig:synthetic-results} presents the experimental results across the selected synthetic domains. Each plot illustrates the deviation of the computed aggregated object from the original base object as a function of the outlier fraction $k/n$. The results shown represent boxplots of the aggregation after 10 runs each.
Table~\ref{tab:results-summary} shows a summary of the results across $k$ in terms of $\mathcal{A}_{error}$, with detailed tables shown in the appendix.

The top row of each subfigure corresponds to results obtained using the metric distance, while the bottom row shows results based on the non-metric squared distance. The boxplot hues represent different minimization criteria and comparison methods. 

As can be seen, $\qdm_r$ consistently outperforms traditional methods by a wide margin, remaining robust even for very high outlier percentages of up to $98\%$, or only 2 inliers. This is not only for the metric case, but also for the non-metric squared distance where comparable methods instantly break down due to the inclusion of very large distances.
Notably, soft computation often remains robust even when $r$ is greater than the expected number of outliers.


\subsection{Results on Real Data}
\label{subsec:results-real}

The real data experiment provides an application of information fusion to the aggregation of multiple predictions. Specifically, for each input image, a model generates multiple estimates of cell migration direction from rotated versions of the image. After correcting for the applied rotations, these predictions represent alternative estimates of the same underlying direction and are combined into a single result. To evaluate the robustness of this fusion process, we progressively replace predictions with randomly generated outliers and measure the deviation of the aggregated direction from the ground truth.

\subsubsection{Data Generation}
The real datasets consist of 1381 and 2141 generated images, each associated with 14 model predictions and ground truth. In our experiments, we assume each of the 14 1D-rotations predicted by the model to be an inlier, and replace $k = \{0, \dots, 12\}$ rotations with random outliers in the interval $[0, 360)$, to generate sets with a minimum number of 2 inliers.
Results are compared to the ground truth $\bar{o}$ contained in the dataset.

It should be noted that it is not guaranteed for the ground truth to be the central object of the prediction results in these datasets, as the prediction model can introduce its own bias. Nevertheless, we use this value as target in the assumption that the original set without outliers is not known.

\subsubsection{Influence of Temperature}
\label{sec:temperature-real}
Similar to the synthetic vector and 3D rotation dataset, the TTA datasets nih3t3 and u373 are solved using soft quantile optimization. As such, the Temperature parameter $T$ influences the optimization and result. Table~\ref{tab:temperature} shows the median $\mathcal{A}_{error}$ results over all $r$ and $k$ for these datasets. Detailed results are shown in Appendix~\ref{appendix:details-temperature}.
As before, the distance has been normalized so that a distance of 1 corresponds to the maximum angular distance of 180 degrees.

In our experiments, the best overall Temperature for these datasets is $T=5.0$ for metric distance, and $T=2.0$ for the Non-Metric distance, which is why we use these values in the following for both datasets.
As seen in the detailed results, the optimal temperature for the real dataset is less independent of $r$ as in the synthetic dataset, however the results are still very stable across $T<20.0$. Again, the best temperature for $r \geq 0.5$ is very small, suggesting the equalizing of values to be advantageous if outliers have to be included in the computation.

\subsubsection{Results}

\begin{figure*}[t]
    \centering
    \begin{tikzpicture}
       \node[] (a-nih3t3) {\includegraphics[width=1.0\textwidth]{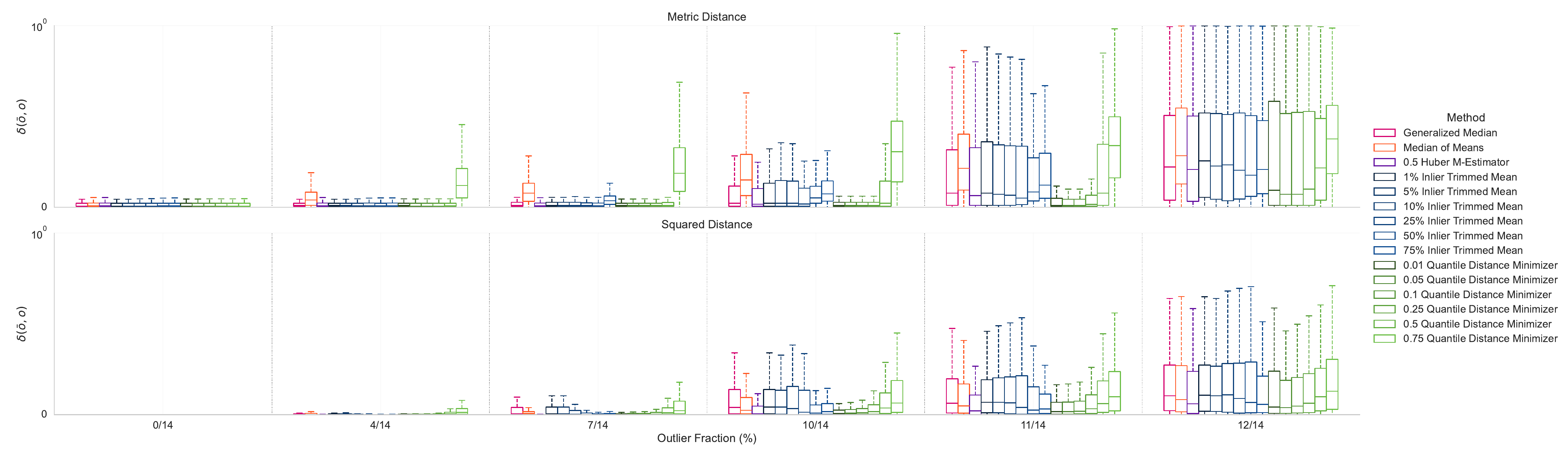}}; 
       \node[below=0cm of a-nih3t3] (a) {a) nih3t3 dataset.};

       \node[below=0cm of a] (b-u373) {\includegraphics[width=1.0\textwidth]{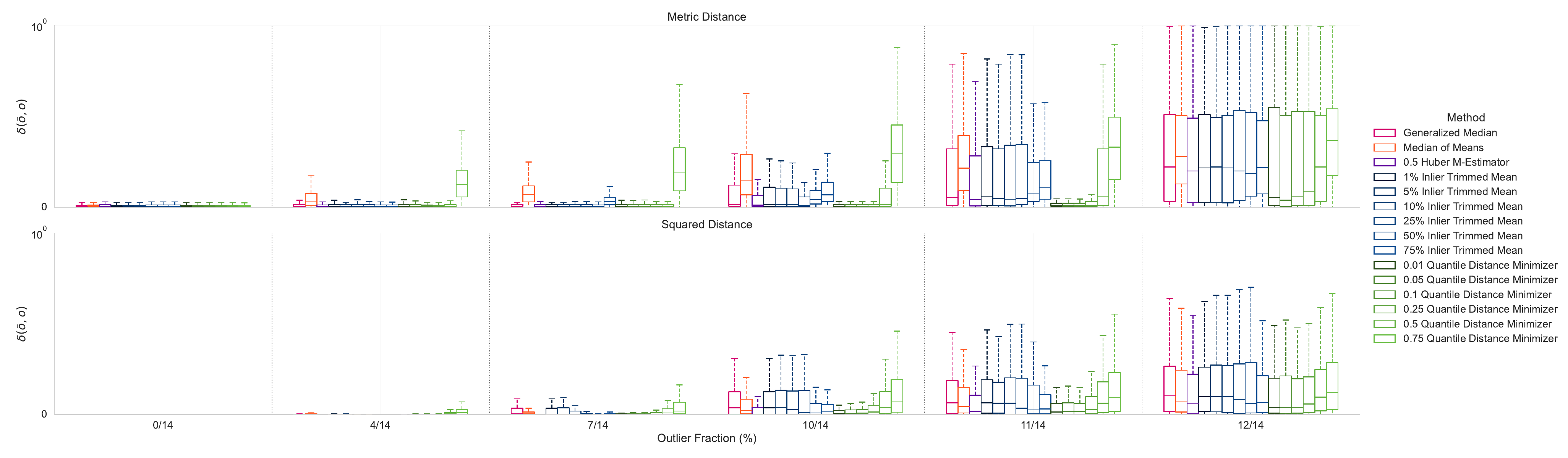}}; 
       \node[below=0cm of b-u373] (b) {b) u373 dataset.};
    \end{tikzpicture}
    \caption{Boxplot results for the real datasets.}
    \label{fig:real-results}
\end{figure*}

Figure~\ref{fig:real-results} shows the boxplots of the real dataset results for all $k$.
Table~\ref{tab:results-summary} shows the $\mathcal{A}_{error}$ of the various methods, with the error computed using the ground truth of the dataset.
Similar to the synthetic datasets, $\qdm_r$ consistently outperforms all comparison methods for the real datasets, with only the very high $r>0.5$ showing worse results, as much more outliers are included in this case.

As seen in Figure~\ref{fig:real-results}, and the detailed results in the appendix, $\qdm_r$ performs best for outlier fractions of $10/14$ to $12/14$ in the real datasets, i.e. cases with high number of outliers up to only 2 inliers remaining. Naturally, $r\geq 0.5$ do not perform well in these circumstances as they always include outliers.

Interestingly, since only 14 objects are included in each set, a hard-quantile case for any $r < 0.07 \approx 1/14$ would necessarily compute the result with only one object, which would be a quantile distance of 0 for any object, making the aggregation result random. The soft computation formulation, however, manages to select an object more likely to lie in the center of the inlier cluster through small, but existing influences of the other objects in the soft computation. This normally undesired effect even leads to a better performance than all comparison methods, showing the applicability of $\qdm_r$ with small $r$ even in cases with low number of objects.


\subsection{Discussion}

Section~\ref{subsec:results-synthetic} and \ref{subsec:results-real} showed the results of $\qdm_r$ for both synthetic and real datasets of 5 different domains and metrics.
As expected, the GM with metric distance is robust up to 50\% outliers for metric distance only, matching the theoretical results in \citep{Nienkötter2025}. It deviates significantly only beyond this breakdown point. With non-metric squared distances, the GM generally lacks robustness -- even at low outlier levels -- since outliers’ squared distances heavily influence results. This is clear in the vector case, where the GM reduces to the non-robust arithmetic mean.
This effect is reduced in the ranking and clustering datasets, where the GM shows more resilience despite the non-metric squared distance. In both cases, the bounded distance in interval $[0,1]$ leads to outliers having a limited impact, suggesting non-metric functions can sometimes support robust aggregation. This aligns with \citep{Nienkötter2025}, which highlights special cases of robustness for non-metric distances.

Minimizing $\qdm_r$ yields significantly more robust results in both metric and non-metric settings. This method considers only the distances up to the selected quantile, thereby excluding the objects with the largest distances from influencing the computed aggregated object. As a result, outliers are effectively ignored once they lie beyond the chosen quantile threshold. Furthermore, because the quantile computations are based on the relative ordering of distances rather than their absolute magnitude, large squared distances from outliers do not dominate the minimization. This property enables these methods to maintain robustness even when using non-metric distance functions such as squared distances.

Interestingly, the soft-quantile formulation can help finding a robust object even in cases where a hard-quantile formulation would be meaningless, such as in low-count cases like the real dataset. Even for small $r$, the soft computation leads to a result in the inlier set due to small influences of other objects for when the hard computation would lead to uniform results of 0.

Of the comparison methods, none shows a similar robustness to (soft) quantile distance minimization. Especially in the case of the vectors dataset, all comparison methods are overwhelmingly influenced by outliers, leading to results two orders of magnitude worse than $\qdm_r$, as seen in Table~\ref{tab:results-summary}. For other datasets, this difference is less pronounced, but still visible.

Taken together, these experiments demonstrate the applicability of QDM to robust information fusion across a diverse range of representation spaces. Although the objects being aggregated differ across the experiments, they share the same underlying task: combining multiple estimates of a common underlying object into a single representative result in the presence of potentially corrupted inputs. The results show that QDM accommodates both continuous and discrete representations, as well as metric and non-metric dissimilarity functions. Its robust performance across the evaluated settings highlights its potential as a general framework for robust information fusion when the contributing estimates are affected by outliers.

\section{Conclusion}
\label{sec:conclusion}

We introduced the rank-based Quantile Distance Minimizer $\qdm_r$ for robust aggregation. Using a random sampling strategy in combination with soft formulations of operators, we enable effective gradient-based optimization even with over 90\% outliers. Experiments across five continuous and discrete domains with synthetic and real cases shows this method remains robust against very high outlier proportions, including with non-metric squared distances. Comparisons with popular robust computation methods show the competitiveness and high parameter-robustness of (soft) quantile computation.

This work is an initial step toward robust aggregation in arbitrary spaces, with room for further development. 
As discussed in Section~\ref{sec:m-estimator}, we followed the principles of quantile regression for robust aggregation, because M-estimators for non-metric distances generally remain non-metric, while for metric distances only loss functions satisfying strong conditions preserve the metric property. Therefore the resulting estimator tends to inherit the robustness issues of non-metric aggregation.
Nevertheless, a more systematic study of M-estimators for aggregation in arbitrary spaces remains open. In particular, it is worth investigating which combinations of loss function and distance function preserve the metric property, and whether such combinations can match the breakdown point guarantees of GM or $\qdm_r$. A further open question is whether the quantile-based criterion and a bounded-influence M-estimator can be combined, for example by using $\qdm_r$ as an initialization for a subsequent M-estimation step, or by replacing the hard quantile with a smoothly truncated loss that keeps the rank-based character of the estimator while remaining differentiable.
Additionally, advanced robust statistics techniques \citep{Diakonikolas_Book_2023}, such as median of means \citep{Lecue2020} and MISRE \citep{Yang2021}, could be adapted for this problem.

\section*{Acknowledgements}
This work was supported by the National Natural Science Foundation of China, grant number W2433165 and by the Deutsche Forschungsgemeinschaft (DFG: CRC 1450 – 431460824, SPP2363).

\section*{Declaration of generative AI and AI-assisted technologies in the manuscript preparation process}
During the preparation of this work the authors used ChatGPT and DeepSeek to restructure and rephrase selected passages, improve readability of the manuscript, and assistance in proof construction. After using these services, the authors reviewed and edited the content as needed and take full responsibility for the content of the published article.

\printcredits

\bibliographystyle{cas-model2-names}

\bibliography{References}



\FloatBarrier
\appendix

\section{Detailed Results for Synthetic Data}
\label{appendix:details-synthetic}

Tables~\ref{appendix-tab:details-vectors} to \ref{appendix-tab:details-clsterings} show detailed results for the synthetic data, displayed in the main text in Figure~\ref{fig:synthetic-results} and summarized in Table~\ref{tab:results-summary}. The best value in each column is marked in bold.
As can be seen, $\qdm_r$ outperforms comparison methods for most fractions of outliers, only being equal or slightly worse for very low numbers of outliers. 
Interestingly, $\qdm_r$ in the soft formulation is far more robust than the $r$ suggests, often being robust even if the distance is computed to an outlier, such as $\qdm_{0.25}$ in both vector and 3D rotation datasets for over $90\%$ outliers. This is in contrast to the hard quantile formulation in the rankings and clusterings dataset, where -- as expected -- $\qdm_r$ breaks down immediately if the fraction of inliers is smaller than the chosen quantile.

\begin{table*}[ht]
\caption{Detailed results for the vector dataset.}
\label{appendix-tab:details-vectors}
\scriptsize
\begin{tabular}{l|llllllllll|l}
\toprule
& & 0\% & 25\% & 50\% & 75\% & 90\% & 95\% & 96\% & 97\% & 98\% & $\mathcal{A}_{error}$ \\
\midrule
\multirow{21}{*}{\rotatebox[origin=c]{90}{Metric Distance}} & Generalized Median & \textbf{0.002} & 0.007 & 0.084 & 0.828 & 0.876 & 0.891 & 0.893 & 0.894 & 0.897 & 0.382 \\
& Median of Means & \textbf{0.002} & 0.206 & 0.446 & 0.664 & 0.815 & 0.866 & 0.870 & 0.883 & 0.891 & 0.445 \\
& 0.5 Huber M-Estimator & \textbf{0.002} & 0.015 & 0.092 & 0.828 & 0.876 & 0.891 & 0.893 & 0.894 & 0.897 & 0.386 \\
& 1\% Inlier Trimmed Mean & 0.006 & 0.011 & 0.019 & 0.842 & 0.867 & 0.892 & 0.893 & 0.893 & 0.893 & 0.386 \\
& 5\% Inlier Trimmed Mean & 0.008 & 0.010 & 0.015 & 0.836 & 0.875 & 0.887 & 0.891 & 0.891 & 0.891 & 0.389 \\
& 10\% Inlier Trimmed Mean & 0.006 & 0.009 & 0.012 & 0.869 & 0.875 & 0.896 & 0.896 & 0.896 & 0.896 & 0.393 \\
& 25\% Inlier Trimmed Mean & 0.005 & 0.007 & 0.007 & 0.866 & 0.883 & 0.898 & 0.893 & 0.894 & 0.894 & 0.394 \\
& 50\% Inlier Trimmed Mean & 0.004 & 0.004 & \textbf{0.003} & 0.879 & 0.886 & 0.899 & 0.899 & 0.899 & 0.900 & 0.400 \\
& 75\% Inlier Trimmed Mean & 0.003 & \textbf{0.002} & 0.274 & 0.904 & 0.891 & 0.895 & 0.894 & 0.895 & 0.897 & 0.430 \\
\cmidrule(lr){2-12}
& 0.01 Quantile Distance Minimizer & \textbf{0.002} & \textbf{0.002} & \textbf{0.003} & \textbf{0.004} & 0.008 & 0.017 & 0.016 & \textbf{0.020} & \textbf{0.022} & \textbf{0.004} \\
& 0.02 Quantile Distance Minimizer & \textbf{0.002} & \textbf{0.002} & \textbf{0.003} & \textbf{0.004} & \textbf{0.007} & 0.017 & 0.016 & \textbf{0.020} & \textbf{0.022} & \textbf{0.004} \\
& 0.03 Quantile Distance Minimizer & \textbf{0.002} & \textbf{0.002} & \textbf{0.003} & \textbf{0.004} & \textbf{0.007} & 0.017 & 0.016 & \textbf{0.020} & \textbf{0.022} & \textbf{0.004} \\
& 0.04 Quantile Distance Minimizer & \textbf{0.002} & \textbf{0.002} & \textbf{0.003} & \textbf{0.004} & \textbf{0.007} & 0.017 & 0.016 & \textbf{0.020} & \textbf{0.022} & \textbf{0.004} \\
& 0.05 Quantile Distance Minimizer & \textbf{0.002} & \textbf{0.002} & \textbf{0.003} & \textbf{0.004} & \textbf{0.007} & 0.017 & 0.016 & \textbf{0.020} & \textbf{0.022} & \textbf{0.004} \\
& 0.1 Quantile Distance Minimizer & \textbf{0.002} & \textbf{0.002} & \textbf{0.003} & \textbf{0.004} & \textbf{0.007} & 0.015 & 0.016 & \textbf{0.020} & \textbf{0.022} & \textbf{0.004} \\
& 0.25 Quantile Distance Minimizer & \textbf{0.002} & \textbf{0.002} & \textbf{0.003} & \textbf{0.004} & \textbf{0.007} & \textbf{0.011} & \textbf{0.013} & \textbf{0.020} & \textbf{0.022} & \textbf{0.004} \\
& 0.5 Quantile Distance Minimizer & \textbf{0.002} & 0.007 & 0.084 & 0.828 & 0.876 & 0.891 & 0.893 & 0.894 & 0.897 & 0.382 \\
& 0.75 Quantile Distance Minimizer & \textbf{0.002} & 0.447 & 0.483 & 0.526 & 0.569 & 0.600 & 0.610 & 0.626 & 0.645 & 0.471 \\
\midrule
\multirow{21}{*}{\rotatebox[origin=c]{90}{Non-Metric Distance}} & Generalized Median & \textbf{0.000} & 0.050 & 0.200 & 0.459 & 0.657 & 0.732 & 0.748 & 0.765 & 0.781 & 0.272 \\
& Median of Means & \textbf{0.000} & 0.047 & 0.193 & 0.463 & 0.673 & 0.742 & 0.761 & 0.785 & 0.786 & 0.276 \\
& 0.5 Huber M-Estimator & \textbf{0.000} & \textbf{0.000} & \textbf{0.000} & 0.779 & 0.798 & 0.808 & 0.810 & 0.810 & 0.812 & 0.352 \\
& 1\% Inlier Trimmed Mean & \textbf{0.000} & 0.001 & 0.478 & 0.501 & 0.708 & 0.732 & 0.741 & 0.747 & 0.756 & 0.313 \\
& 2\% Inlier Trimmed Mean & \textbf{0.000} & 0.001 & 0.548 & 0.587 & 0.715 & 0.749 & 0.753 & 0.762 & 0.758 & 0.340 \\
& 3\% Inlier Trimmed Mean & \textbf{0.000} & \textbf{0.000} & 0.568 & 0.601 & 0.722 & 0.754 & 0.746 & 0.764 & 0.760 & 0.349 \\
& 4\% Inlier Trimmed Mean & \textbf{0.000} & \textbf{0.000} & 0.589 & 0.610 & 0.704 & 0.750 & 0.750 & 0.775 & 0.771 & 0.354 \\
& 5\% Inlier Trimmed Mean & \textbf{0.000} & \textbf{0.000} & 0.599 & 0.622 & 0.701 & 0.749 & 0.749 & 0.761 & 0.788 & 0.358 \\
& 10\% Inlier Trimmed Mean & \textbf{0.000} & \textbf{0.000} & 0.636 & 0.656 & 0.733 & 0.755 & 0.756 & 0.765 & 0.767 & 0.372 \\
& 25\% Inlier Trimmed Mean & \textbf{0.000} & \textbf{0.000} & 0.696 & 0.696 & 0.752 & 0.771 & 0.771 & 0.784 & 0.788 & 0.394 \\
& 50\% Inlier Trimmed Mean & \textbf{0.000} & \textbf{0.000} & 0.797 & 0.743 & 0.768 & 0.772 & 0.777 & 0.788 & 0.790 & 0.423 \\
& 75\% Inlier Trimmed Mean & \textbf{0.000} & \textbf{0.000} & 0.357 & 0.817 & 0.791 & 0.796 & 0.795 & 0.792 & 0.798 & 0.364 \\
\cmidrule(lr){2-12}
& 0.01 Quantile Distance Minimizer & \textbf{0.000} & \textbf{0.000} & \textbf{0.000} & \textbf{0.000} & \textbf{0.000} & \textbf{0.000} & \textbf{0.000} & \textbf{0.000} & \textbf{0.000} & \textbf{0.000} \\
& 0.02 Quantile Distance Minimizer & \textbf{0.000} & \textbf{0.000} & \textbf{0.000} & \textbf{0.000} & \textbf{0.000} & \textbf{0.000} & \textbf{0.000} & \textbf{0.000} & \textbf{0.000} & \textbf{0.000} \\
& 0.03 Quantile Distance Minimizer & \textbf{0.000} & \textbf{0.000} & \textbf{0.000} & \textbf{0.000} & \textbf{0.000} & \textbf{0.000} & \textbf{0.000} & \textbf{0.000} & \textbf{0.000} & \textbf{0.000} \\
& 0.04 Quantile Distance Minimizer & \textbf{0.000} & \textbf{0.000} & \textbf{0.000} & \textbf{0.000} & \textbf{0.000} & \textbf{0.000} & \textbf{0.000} & \textbf{0.000} & \textbf{0.000} & \textbf{0.000} \\
& 0.05 Quantile Distance Minimizer & \textbf{0.000} & \textbf{0.000} & \textbf{0.000} & \textbf{0.000} & \textbf{0.000} & \textbf{0.000} & \textbf{0.000} & \textbf{0.000} & \textbf{0.000} & \textbf{0.000} \\
& 0.1 Quantile Distance Minimizer & \textbf{0.000} & \textbf{0.000} & \textbf{0.000} & \textbf{0.000} & \textbf{0.000} & \textbf{0.000} & \textbf{0.000} & 0.001 & 0.001 & \textbf{0.000} \\
& 0.25 Quantile Distance Minimizer & \textbf{0.000} & \textbf{0.000} & \textbf{0.000} & 0.001 & 0.003 & 0.801 & 0.813 & 0.812 & 0.813 & 0.061 \\
& 0.5 Quantile Distance Minimizer & \textbf{0.000} & 0.050 & 0.200 & 0.459 & 0.657 & 0.732 & 0.748 & 0.765 & 0.781 & 0.272 \\
& 0.75 Quantile Distance Minimizer & \textbf{0.000} & 0.211 & 0.240 & 0.280 & 0.319 & 0.350 & 0.360 & 0.377 & 0.397 & 0.241 \\
\bottomrule
\end{tabular}
\end{table*}

\begin{table*}[ht]
\caption{Detailed results for the 3D rotations dataset.}
\label{appendix-tab:details-rotations}
\scriptsize
\begin{tabular}{l|llllllllll|l}
\toprule
&  & 0\% & 25\% & 50\% & 75\% & 90\% & 95\% & 96\% & 97\% & 98\% & $\mathcal{A}_{error}$\\
\midrule
\multirow{21}{*}{\rotatebox[origin=c]{90}{Metric Distance}} & Generalized Median & 0.001 & 0.001 & 0.001 & 0.004 & 0.049 & 0.209 & 0.261 & 0.299 & 0.302 & 0.025 \\
& Median of Means & 0.001 & 0.044 & 0.115 & 0.217 & 0.277 & 0.313 & 0.324 & 0.318 & 0.338 & 0.134 \\
& 0.5 Huber M-Estimator & 0.001 & 0.013 & 0.035 & 0.130 & 0.264 & 0.304 & 0.313 & 0.323 & 0.329 & 0.086 \\
& 1\% Inlier Trimmed Mean & \textbf{0.000} & \textbf{0.000} & 0.001 & 0.004 & 0.019 & 0.240 & 0.277 & 0.277 & 0.296 & 0.023 \\
& 2\% Inlier Trimmed Mean & \textbf{0.000} & \textbf{0.000} & 0.001 & 0.004 & 0.014 & 0.301 & 0.301 & 0.301 & 0.333 & 0.026 \\
& 3\% Inlier Trimmed Mean & \textbf{0.000} & \textbf{0.000} & 0.001 & 0.003 & 0.012 & 0.242 & 0.243 & 0.243 & 0.285 & 0.022 \\
& 4\% Inlier Trimmed Mean & \textbf{0.000} & \textbf{0.000} & 0.001 & 0.003 & 0.010 & 0.285 & 0.312 & 0.312 & 0.321 & 0.025 \\
& 5\% Inlier Trimmed Mean & \textbf{0.000} & \textbf{0.000} & 0.001 & 0.003 & 0.008 & 0.272 & 0.300 & 0.300 & 0.300 & 0.024 \\
& 10\% Inlier Trimmed Mean & \textbf{0.000} & \textbf{0.000} & 0.001 & 0.002 & 0.005 & 0.295 & 0.295 & 0.295 & 0.295 & 0.024 \\
& 25\% Inlier Trimmed Mean & \textbf{0.000} & 0.001 & 0.001 & 0.003 & 0.130 & 0.329 & 0.350 & 0.347 & 0.348 & 0.037 \\
& 50\% Inlier Trimmed Mean & 0.001 & 0.001 & 0.002 & 0.096 & 0.180 & 0.281 & 0.324 & 0.334 & 0.345 & 0.060 \\
& 75\% Inlier Trimmed Mean & 0.001 & 0.002 & 0.065 & 0.162 & 0.235 & 0.296 & 0.314 & 0.321 & 0.339 & 0.096 \\
\cmidrule(lr){2-12}
& 0.01 Quantile Distance Minimizer & 0.001 & \textbf{0.000} & \textbf{0.000} & \textbf{0.001} & \textbf{0.002} & \textbf{0.004} & \textbf{0.005} & \textbf{0.007} & 0.400 & \textbf{0.011} \\
& 0.02 Quantile Distance Minimizer & 0.001 & \textbf{0.000} & \textbf{0.000} & \textbf{0.001} & \textbf{0.002} & \textbf{0.004} & \textbf{0.005} & \textbf{0.007} & 0.400 & \textbf{0.011} \\
& 0.03 Quantile Distance Minimizer & 0.001 & \textbf{0.000} & 0.001 & \textbf{0.001} & \textbf{0.002} & \textbf{0.004} & \textbf{0.005} & \textbf{0.007} & 0.400 & \textbf{0.011} \\
& 0.04 Quantile Distance Minimizer & 0.001 & \textbf{0.000} & 0.001 & \textbf{0.001} & \textbf{0.002} & \textbf{0.004} & \textbf{0.005} & \textbf{0.007} & 0.400 & \textbf{0.011} \\
& 0.05 Quantile Distance Minimizer & 0.001 & \textbf{0.000} & 0.001 & \textbf{0.001} & 0.003 & \textbf{0.004} & \textbf{0.005} & \textbf{0.007} & 0.400 & \textbf{0.011} \\
& 0.1 Quantile Distance Minimizer & 0.001 & \textbf{0.000} & 0.001 & \textbf{0.001} & 0.003 & \textbf{0.004} & \textbf{0.005} & \textbf{0.007} & 0.414 & 0.012 \\
& 0.25 Quantile Distance Minimizer & 0.001 & \textbf{0.000} & 0.001 & \textbf{0.001} & 0.003 & 0.005 & 0.006 & 0.009 & 0.394 & \textbf{0.011} \\
& 0.5 Quantile Distance Minimizer & 0.001 & 0.001 & 0.001 & 0.004 & 0.038 & 0.204 & 0.267 & 0.273 & 0.303 & 0.024 \\
& 0.75 Quantile Distance Minimizer & 0.001 & 0.158 & 0.240 & 0.246 & 0.281 & 0.297 & 0.275 & 0.279 & \textbf{0.280} & 0.210 \\
\midrule
\multirow{21}{*}{\rotatebox[origin=c]{90}{Non-Metric Distance}} & Generalized Median & \textbf{0.000} & 0.001 & 0.003 & 0.010 & 0.037 & 0.073 & 0.071 & 0.087 & \textbf{0.088} & 0.013 \\
& Median of Means & \textbf{0.000} & 0.002 & 0.013 & 0.052 & 0.081 & 0.100 & 0.106 & 0.106 & 0.108 & 0.029 \\
& 0.5 Huber M-Estimator & \textbf{0.000} & \textbf{0.000} & \textbf{0.000} & 0.002 & 0.032 & 0.084 & 0.091 & 0.098 & 0.103 & 0.010 \\
& 1\% Inlier Trimmed Mean & \textbf{0.000} & \textbf{0.000} & \textbf{0.000} & 0.009 & 0.054 & 0.076 & 0.065 & 0.081 & \textbf{0.088} & 0.012 \\
& 2\% Inlier Trimmed Mean & \textbf{0.000} & \textbf{0.000} & \textbf{0.000} & 0.003 & 0.078 & 0.083 & 0.078 & 0.098 & 0.115 & 0.014 \\
& 3\% Inlier Trimmed Mean & \textbf{0.000} & \textbf{0.000} & \textbf{0.000} & 0.002 & 0.053 & 0.059 & 0.053 & 0.074 & 0.091 & 0.010 \\
& 4\% Inlier Trimmed Mean & \textbf{0.000} & \textbf{0.000} & \textbf{0.000} & 0.003 & 0.065 & 0.081 & 0.082 & 0.094 & 0.118 & 0.013 \\
& 5\% Inlier Trimmed Mean & \textbf{0.000} & \textbf{0.000} & \textbf{0.000} & 0.004 & 0.066 & 0.072 & 0.074 & 0.090 & 0.095 & 0.013 \\
& 10\% Inlier Trimmed Mean & \textbf{0.000} & \textbf{0.000} & \textbf{0.000} & 0.002 & 0.067 & 0.074 & 0.087 & 0.106 & 0.106 & 0.012 \\
& 25\% Inlier Trimmed Mean & \textbf{0.000} & \textbf{0.000} & \textbf{0.000} & \textbf{0.000} & 0.061 & 0.093 & 0.122 & 0.123 & 0.120 & 0.013 \\
& 50\% Inlier Trimmed Mean & \textbf{0.000} & \textbf{0.000} & \textbf{0.000} & 0.008 & 0.057 & 0.082 & 0.105 & 0.113 & 0.133 & 0.014 \\
& 75\% Inlier Trimmed Mean & \textbf{0.000} & \textbf{0.000} & 0.004 & 0.027 & 0.073 & 0.092 & 0.098 & 0.108 & 0.115 & 0.021 \\
\cmidrule(lr){2-12}
& 0.01 Quantile Distance Minimizer & \textbf{0.000} & \textbf{0.000} & \textbf{0.000} & \textbf{0.000} & \textbf{0.000} & \textbf{0.001} & \textbf{0.004} & 0.077 & 0.143 & \textbf{0.004} \\
& 0.02 Quantile Distance Minimizer & \textbf{0.000} & \textbf{0.000} & \textbf{0.000} & \textbf{0.000} & \textbf{0.000} & \textbf{0.001} & \textbf{0.004} & 0.073 & 0.143 & \textbf{0.004} \\
& 0.03 Quantile Distance Minimizer & \textbf{0.000} & \textbf{0.000} & \textbf{0.000} & \textbf{0.000} & \textbf{0.000} & \textbf{0.001} & 0.005 & 0.070 & 0.143 & \textbf{0.004} \\
& 0.04 Quantile Distance Minimizer & \textbf{0.000} & \textbf{0.000} & \textbf{0.000} & \textbf{0.000} & \textbf{0.000} & \textbf{0.001} & 0.005 & 0.070 & 0.142 & \textbf{0.004} \\
& 0.05 Quantile Distance Minimizer & \textbf{0.000} & \textbf{0.000} & \textbf{0.000} & \textbf{0.000} & \textbf{0.000} & \textbf{0.001} & 0.005 & \textbf{0.069} & 0.142 & \textbf{0.004} \\
& 0.1 Quantile Distance Minimizer & \textbf{0.000} & \textbf{0.000} & \textbf{0.000} & \textbf{0.000} & \textbf{0.000} & 0.002 & 0.008 & 0.138 & 0.120 & 0.005 \\
& 0.25 Quantile Distance Minimizer & \textbf{0.000} & \textbf{0.000} & \textbf{0.000} & \textbf{0.000} & 0.001 & 0.022 & 0.073 & 0.096 & 0.098 & 0.005 \\
& 0.5 Quantile Distance Minimizer & \textbf{0.000} & \textbf{0.000} & 0.003 & 0.012 & 0.050 & 0.071 & 0.075 & 0.087 & \textbf{0.088} & 0.013 \\
& 0.75 Quantile Distance Minimizer & \textbf{0.000} & 0.013 & 0.087 & 0.096 & 0.127 & 0.130 & 0.077 & 0.110 & 0.108 & 0.067 \\
\bottomrule
\end{tabular}
\end{table*}

\begin{table*}[ht]
\caption{Detailed results for the rankings dataset.}
\label{appendix-tab:details-rankings}
\scriptsize
\begin{tabular}{l|llllllllll|l}
\toprule
&  & 0\% & 25\% & 50\% & 75\% & 90\% & 95\% & 96\% & 97\% & 98\% & $\mathcal{A}_{error}$ \\
\midrule
\multirow{21}{*}{\rotatebox[origin=c]{90}{Metric Distance}} & Generalized Median & \textbf{0.000} & \textbf{0.000} & 0.133 & 0.822 & 0.956 & 0.956 & 0.978 & 0.967 & 0.978 & 0.366 \\
& Median of Means & 0.022 & 0.067 & 0.244 & 0.778 & 0.900 & 0.933 & 0.933 & 0.944 & 0.922 & 0.401 \\
& 0.5 Huber M-Estimator & \textbf{0.000} & 0.078 & 0.311 & 0.756 & 0.889 & 0.944 & 0.944 & 0.956 & 0.956 & 0.394 \\
& 1\% Inlier Trimmed Mean & 0.011 & 0.011 & 0.067 & 0.789 & 0.933 & 0.933 & 0.933 & 0.933 & 0.933 & 0.334 \\
& 2\% Inlier Trimmed Mean & 0.011 & 0.022 & 0.067 & 0.756 & 0.919 & 0.897 & 0.897 & 0.908 & 0.908 & 0.335 \\
& 3\% Inlier Trimmed Mean & 0.022 & 0.022 & 0.033 & 0.767 & 0.933 & 0.933 & 0.933 & 0.944 & 0.944 & 0.335 \\
& 4\% Inlier Trimmed Mean & 0.022 & 0.022 & 0.033 & 0.800 & 0.933 & 0.933 & 0.933 & 0.944 & 0.944 & 0.338 \\
& 5\% Inlier Trimmed Mean & 0.022 & 0.022 & 0.033 & 0.811 & 0.933 & 0.933 & 0.933 & 0.933 & 0.933 & 0.336 \\
& 10\% Inlier Trimmed Mean & \textbf{0.000} & \textbf{0.000} & \textbf{0.022} & 0.833 & 0.944 & 0.922 & 0.922 & 0.933 & 0.933 & 0.322 \\
& 25\% Inlier Trimmed Mean & \textbf{0.000} & \textbf{0.000} & 0.036 & 0.874 & 0.956 & 0.944 & 0.944 & 0.956 & 0.956 & 0.328 \\
& 50\% Inlier Trimmed Mean & \textbf{0.000} & \textbf{0.000} & 0.028 & 0.867 & 0.933 & 0.933 & 0.933 & 0.933 & 0.933 & 0.333 \\
& 75\% Inlier Trimmed Mean & \textbf{0.000} & \textbf{0.000} & 0.089 & 0.889 & 0.956 & 0.956 & 0.956 & 0.956 & 0.967 & 0.352 \\
\cmidrule(lr){2-12}
& 0.01 Quantile Distance Minimizer & 0.089 & 0.100 & 0.111 & \textbf{0.222} & \textbf{0.700} & \textbf{0.733} & \textbf{0.722} & \textbf{0.722} & \textbf{0.722} & \textbf{0.234} \\
& 0.02 Quantile Distance Minimizer & 0.067 & 0.033 & 0.056 & 0.711 & 0.822 & 0.822 & 0.833 & 0.800 & 0.778 & 0.288 \\
& 0.03 Quantile Distance Minimizer & 0.033 & 0.022 & 0.056 & 0.444 & 0.822 & 0.833 & 0.822 & 0.800 & 0.833 & 0.257 \\
& 0.04 Quantile Distance Minimizer & 0.033 & 0.022 & 0.044 & 0.811 & 0.833 & 0.878 & 0.911 & 0.856 & 0.900 & 0.298 \\
& 0.05 Quantile Distance Minimizer & 0.022 & 0.022 & 0.044 & 0.856 & 0.889 & 0.889 & 0.889 & 0.889 & 0.900 & 0.312 \\
& 0.1 Quantile Distance Minimizer & 0.022 & 0.044 & \textbf{0.022} & 0.878 & 0.911 & 0.900 & 0.889 & 0.889 & 0.911 & 0.316 \\
& 0.25 Quantile Distance Minimizer & 0.022 & 0.056 & 0.089 & 0.900 & 0.889 & 0.911 & 0.922 & 0.911 & 0.911 & 0.333 \\
& 0.5 Quantile Distance Minimizer & 0.056 & 0.011 & 0.178 & 0.856 & 0.933 & 0.911 & 0.911 & 0.911 & 0.933 & 0.383 \\
& 0.75 Quantile Distance Minimizer & 0.067 & 0.178 & 0.422 & 0.667 & 0.844 & 0.856 & 0.878 & 0.867 & 0.844 & 0.446 \\
\midrule
\multirow{21}{*}{\rotatebox[origin=c]{90}{Non-Metric Distance}} & Generalized Median & \textbf{0.000} & 0.010 & 0.127 & 0.490 & 0.790 & 0.892 & 0.871 & 0.913 & 0.913 & 0.269 \\
& Median of Means & \textbf{0.000} & 0.004 & 0.065 & 0.542 & 0.810 & 0.871 & 0.871 & 0.892 & 0.851 & 0.265 \\
& 0.5 Huber M-Estimator & \textbf{0.000} & 0.008 & 0.126 & 0.538 & 0.771 & 0.913 & 0.871 & 0.913 & 0.913 & 0.270 \\
& 1\% Inlier Trimmed Mean & \textbf{0.000} & \textbf{0.000} & 0.091 & 0.506 & 0.851 & 0.871 & 0.871 & 0.871 & 0.871 & 0.273 \\
& 2\% Inlier Trimmed Mean & \textbf{0.000} & \textbf{0.000} & 0.062 & 0.571 & 0.845 & 0.824 & 0.824 & 0.824 & 0.824 & 0.278 \\
& 3\% Inlier Trimmed Mean & \textbf{0.000} & \textbf{0.000} & 0.048 & 0.588 & 0.871 & 0.892 & 0.892 & 0.892 & 0.892 & 0.291 \\
& 4\% Inlier Trimmed Mean & \textbf{0.000} & 0.001 & 0.064 & 0.588 & 0.871 & 0.892 & 0.892 & 0.892 & 0.913 & 0.288 \\
& 5\% Inlier Trimmed Mean & \textbf{0.000} & \textbf{0.000} & 0.064 & 0.605 & 0.871 & 0.892 & 0.892 & 0.892 & 0.913 & 0.290 \\
& 10\% Inlier Trimmed Mean & \textbf{0.000} & 0.002 & 0.040 & 0.588 & 0.871 & 0.871 & 0.871 & 0.871 & 0.871 & 0.280 \\
& 25\% Inlier Trimmed Mean & \textbf{0.000} & \textbf{0.000} & 0.032 & 0.676 & 0.851 & 0.892 & 0.892 & 0.913 & 0.913 & 0.299 \\
& 50\% Inlier Trimmed Mean & \textbf{0.000} & \textbf{0.000} & 0.045 & 0.640 & 0.871 & 0.892 & 0.913 & 0.913 & 0.913 & 0.297 \\
& 75\% Inlier Trimmed Mean & \textbf{0.000} & 0.003 & 0.083 & 0.605 & 0.851 & 0.907 & 0.913 & 0.913 & 0.892 & 0.286 \\
\cmidrule(lr){2-12}
& 0.01 Quantile Distance Minimizer & 0.008 & 0.008 & 0.012 & \textbf{0.054} & \textbf{0.522} & \textbf{0.522} & \textbf{0.522} & \textbf{0.522} & \textbf{0.538} & \textbf{0.112} \\
& 0.02 Quantile Distance Minimizer & 0.004 & 0.001 & 0.003 & 0.491 & 0.676 & 0.658 & 0.640 & 0.658 & 0.677 & 0.197 \\
& 0.03 Quantile Distance Minimizer & \textbf{0.000} & 0.001 & 0.003 & 0.257 & 0.732 & 0.695 & 0.605 & 0.571 & 0.677 & 0.182 \\
& 0.04 Quantile Distance Minimizer & \textbf{0.000} & \textbf{0.000} & \textbf{0.002} & 0.676 & 0.791 & 0.751 & 0.771 & 0.771 & 0.752 & 0.236 \\
& 0.05 Quantile Distance Minimizer & \textbf{0.000} & \textbf{0.000} & \textbf{0.002} & 0.732 & 0.790 & 0.810 & 0.790 & 0.810 & 0.830 & 0.249 \\
& 0.1 Quantile Distance Minimizer & \textbf{0.000} & 0.002 & \textbf{0.002} & 0.771 & 0.790 & 0.732 & 0.790 & 0.771 & 0.790 & 0.254 \\
& 0.25 Quantile Distance Minimizer & \textbf{0.000} & 0.002 & 0.006 & 0.751 & 0.830 & 0.830 & 0.830 & 0.830 & 0.830 & 0.263 \\
& 0.5 Quantile Distance Minimizer & 0.002 & \textbf{0.000} & 0.032 & 0.714 & 0.831 & 0.851 & 0.830 & 0.830 & 0.810 & 0.292 \\
& 0.75 Quantile Distance Minimizer & 0.002 & 0.032 & 0.188 & 0.460 & 0.713 & 0.732 & 0.751 & 0.713 & 0.752 & 0.266 \\
\bottomrule
\end{tabular}
\end{table*}

\begin{table*}[ht]
\caption{Detailed results for the clusterings dataset.}
\label{appendix-tab:details-clsterings}
\scriptsize
\begin{tabular}{l|llllllllll|l}
\toprule
& & 0\% & 25\% & 50\% & 75\% & 90\% & 95\% & 96\% & 97\% & 98\% & $\mathcal{A}_{error}$ \\
\midrule
\multirow{21}{*}{\rotatebox[origin=c]{90}{Metric Distance}} & Generalized Median & \textbf{0.000} & \textbf{0.000} & 0.013 & 0.762 & 0.762 & 0.762 & 0.762 & 0.762 & 0.775 & 0.341 \\
& Median of Means & \textbf{0.000} & 0.025 & 0.025 & 0.762 & 0.775 & 0.775 & 0.775 & 0.775 & 0.775 & 0.351 \\
& 0.5 Huber M-Estimator & \textbf{0.000} & 0.050 & 0.075 & 0.750 & 0.762 & 0.750 & 0.762 & 0.762 & 0.762 & 0.358 \\
& 1\% Inlier Trimmed Mean & \textbf{0.000} & \textbf{0.000} & 0.013 & 0.762 & 0.762 & 0.762 & 0.762 & 0.762 & 0.762 & 0.341 \\
& 2\% Inlier Trimmed Mean & \textbf{0.000} & \textbf{0.000} & \textbf{0.000} & 0.762 & 0.775 & 0.775 & 0.775 & 0.775 & 0.775 & 0.344 \\
& 3\% Inlier Trimmed Mean & \textbf{0.000} & \textbf{0.000} & \textbf{0.000} & 0.762 & 0.762 & 0.775 & 0.775 & 0.775 & 0.775 & 0.343 \\
& 4\% Inlier Trimmed Mean & \textbf{0.000} & \textbf{0.000} & \textbf{0.000} & 0.762 & 0.762 & 0.775 & 0.775 & 0.775 & 0.775 & 0.343 \\
& 5\% Inlier Trimmed Mean & \textbf{0.000} & \textbf{0.000} & \textbf{0.000} & 0.762 & 0.762 & 0.775 & 0.775 & 0.775 & 0.775 & 0.345 \\
& 10\% Inlier Trimmed Mean & \textbf{0.000} & \textbf{0.000} & \textbf{0.000} & 0.762 & 0.762 & 0.762 & 0.762 & 0.762 & 0.762 & 0.346 \\
& 25\% Inlier Trimmed Mean & \textbf{0.000} & \textbf{0.000} & \textbf{0.000} & 0.762 & 0.762 & 0.762 & 0.762 & 0.762 & 0.762 & 0.346 \\
& 50\% Inlier Trimmed Mean & \textbf{0.000} & \textbf{0.000} & \textbf{0.000} & 0.775 & 0.762 & 0.762 & 0.762 & 0.762 & 0.762 & 0.347 \\
& 75\% Inlier Trimmed Mean & \textbf{0.000} & \textbf{0.000} & 0.062 & 0.775 & 0.775 & 0.775 & 0.775 & 0.762 & 0.775 & 0.354 \\
\cmidrule(lr){2-12}
& 0.01 Quantile Distance Minimizer & 0.025 & 0.025 & 0.013 & \textbf{0.000} & 0.013 & \textbf{0.025} & 0.038 & \textbf{0.038} & \textbf{0.038} & 0.031 \\
& 0.02 Quantile Distance Minimizer & \textbf{0.000} & \textbf{0.000} & \textbf{0.000} & \textbf{0.000} & 0.013 & \textbf{0.025} & \textbf{0.025} & \textbf{0.038} & 0.775 & \textbf{0.023} \\
& 0.03 Quantile Distance Minimizer & \textbf{0.000} & \textbf{0.000} & \textbf{0.000} & \textbf{0.000} & 0.025 & \textbf{0.025} & \textbf{0.025} & 0.775 & 0.775 & 0.030 \\
& 0.04 Quantile Distance Minimizer & \textbf{0.000} & \textbf{0.000} & \textbf{0.000} & \textbf{0.000} & \textbf{0.000} & \textbf{0.025} & 0.775 & 0.775 & 0.775 & 0.036 \\
& 0.05 Quantile Distance Minimizer & \textbf{0.000} & \textbf{0.000} & \textbf{0.000} & \textbf{0.000} & \textbf{0.000} & 0.775 & 0.775 & 0.775 & 0.775 & 0.058 \\
& 0.1 Quantile Distance Minimizer & 0.025 & \textbf{0.000} & \textbf{0.000} & \textbf{0.000} & 0.775 & 0.762 & 0.762 & 0.775 & 0.775 & 0.119 \\
& 0.25 Quantile Distance Minimizer & \textbf{0.000} & \textbf{0.000} & \textbf{0.000} & 0.775 & 0.775 & 0.775 & 0.775 & 0.775 & 0.775 & 0.252 \\
& 0.5 Quantile Distance Minimizer & \textbf{0.000} & \textbf{0.000} & 0.025 & 0.775 & 0.775 & 0.775 & 0.775 & 0.775 & 0.775 & 0.351 \\
& 0.75 Quantile Distance Minimizer & \textbf{0.000} & \textbf{0.000} & 0.637 & 0.775 & 0.775 & 0.775 & 0.775 & 0.775 & 0.775 & 0.502 \\
\midrule
\multirow{21}{*}{\rotatebox[origin=c]{90}{Non-Metric Distance}} & Generalized Median & \textbf{0.000} & 0.003 & 0.006 & 0.508 & 0.582 & 0.562 & 0.562 & 0.562 & 0.582 & 0.240 \\
& Median of Means & \textbf{0.000} & 0.001 & 0.001 & 0.601 & 0.601 & 0.601 & 0.601 & 0.601 & 0.601 & 0.261 \\
& 0.5 Huber M-Estimator & \textbf{0.000} & 0.003 & 0.006 & 0.508 & 0.582 & 0.562 & 0.562 & 0.582 & 0.582 & 0.240 \\
& 1\% Inlier Trimmed Mean & \textbf{0.000} & 0.003 & 0.006 & 0.508 & 0.582 & 0.562 & 0.562 & 0.562 & 0.582 & 0.240 \\
& 2\% Inlier Trimmed Mean & \textbf{0.000} & 0.001 & 0.001 & 0.544 & 0.601 & 0.601 & 0.601 & 0.601 & 0.601 & 0.253 \\
& 3\% Inlier Trimmed Mean & \textbf{0.000} & \textbf{0.000} & 0.001 & 0.562 & 0.582 & 0.582 & 0.582 & 0.582 & 0.601 & 0.254 \\
& 4\% Inlier Trimmed Mean & \textbf{0.000} & \textbf{0.000} & \textbf{0.000} & 0.562 & 0.582 & 0.582 & 0.582 & 0.582 & 0.601 & 0.254 \\
& 5\% Inlier Trimmed Mean & \textbf{0.000} & \textbf{0.000} & \textbf{0.000} & 0.562 & 0.582 & 0.582 & 0.582 & 0.582 & 0.601 & 0.259 \\
& 10\% Inlier Trimmed Mean & \textbf{0.000} & \textbf{0.000} & \textbf{0.000} & 0.562 & 0.582 & 0.562 & 0.562 & 0.562 & 0.582 & 0.259 \\
& 25\% Inlier Trimmed Mean & \textbf{0.000} & \textbf{0.000} & \textbf{0.000} & 0.582 & 0.582 & 0.562 & 0.562 & 0.562 & 0.582 & 0.263 \\
& 50\% Inlier Trimmed Mean & \textbf{0.000} & \textbf{0.000} & \textbf{0.000} & 0.601 & 0.582 & 0.562 & 0.562 & 0.562 & 0.582 & 0.267 \\
& 75\% Inlier Trimmed Mean & \textbf{0.000} & \textbf{0.000} & 0.161 & 0.601 & 0.601 & 0.601 & 0.601 & 0.582 & 0.601 & 0.271 \\
\cmidrule(lr){2-12}
& 0.01 Quantile Distance Minimizer & 0.001 & 0.001 & \textbf{0.000} & \textbf{0.000} & \textbf{0.000} & \textbf{0.001} & 0.002 & \textbf{0.002} & \textbf{0.002} & \textbf{0.010} \\
& 0.02 Quantile Distance Minimizer & \textbf{0.000} & \textbf{0.000} & \textbf{0.000} & \textbf{0.000} & \textbf{0.000} & \textbf{0.001} & \textbf{0.001} & \textbf{0.002} & 0.601 & 0.015 \\
& 0.03 Quantile Distance Minimizer & \textbf{0.000} & \textbf{0.000} & \textbf{0.000} & \textbf{0.000} & 0.001 & \textbf{0.001} & \textbf{0.001} & 0.601 & 0.601 & 0.021 \\
& 0.04 Quantile Distance Minimizer & \textbf{0.000} & \textbf{0.000} & \textbf{0.000} & \textbf{0.000} & \textbf{0.000} & \textbf{0.001} & 0.601 & 0.601 & 0.601 & 0.027 \\
& 0.05 Quantile Distance Minimizer & \textbf{0.000} & \textbf{0.000} & \textbf{0.000} & \textbf{0.000} & \textbf{0.000} & 0.601 & 0.601 & 0.601 & 0.601 & 0.045 \\
& 0.1 Quantile Distance Minimizer & 0.001 & \textbf{0.000} & \textbf{0.000} & \textbf{0.000} & 0.601 & 0.582 & 0.582 & 0.601 & 0.601 & 0.089 \\
& 0.25 Quantile Distance Minimizer & \textbf{0.000} & \textbf{0.000} & \textbf{0.000} & 0.601 & 0.601 & 0.601 & 0.601 & 0.601 & 0.601 & 0.195 \\
& 0.5 Quantile Distance Minimizer & \textbf{0.000} & \textbf{0.000} & 0.003 & 0.601 & 0.601 & 0.601 & 0.601 & 0.601 & 0.601 & 0.271 \\
& 0.75 Quantile Distance Minimizer & \textbf{0.000} & 0.003 & 0.375 & 0.526 & 0.601 & 0.601 & 0.601 & 0.601 & 0.601 & 0.342 \\
\bottomrule
\end{tabular}
\end{table*}

\FloatBarrier
\section{Detailed Results for Cell Migration Estimation Data}
\label{appendix:details-real}

Table~\ref{appendix-tab:details-nih3t3} and \ref{appendix-tab:details-u373} show detailed results of the tested real-valued datasets, as shown in the main text in Figure~\ref{fig:real-results}, and summarized in Table~\ref{tab:results-summary}. Shown is the distance of the computed result to the ground truth in degrees, as the median across all images in the respective datasets.

Similar to the synthetic results, $\qdm_r$ outperforms traditional methods for moderate to high numbers of outliers in nearly all cases, and being equal for low outlier cases. Again, due to the soft formulation, the estimator does not break down even with $r$ greater than the number of outliers and using non-metric distances, as inliers still show influence on the result.

\begin{table*}[ht]
\caption{Detailed results for the nih3t3 dataset.}
\label{appendix-tab:details-nih3t3}
\footnotesize
\begin{tabular}{l|lllllll|l}
\toprule
&  & 0/14 & 4/14 & 7/14 & 10/14 & 11/14 & 12/14 & $\mathcal{A}_{error}$ \\
\midrule
\multirow{21}{*}{\rotatebox[origin=c]{90}{Metric Distance}} & Generalized Median & \textbf{0.006} & 0.011 & 0.011 & 0.022 & 0.078 & 0.222 & 0.069 \\
& Median of Means & 0.008 & 0.041 & 0.078 & 0.150 & 0.215 & 0.284 & 0.127 \\
& 0.5 Huber M-Estimator & 0.008 & 0.008 & 0.009 & 0.018 & 0.065 & 0.209 & 0.067 \\
& 1\% Inlier Trimmed Mean & \textbf{0.006} & 0.011 & 0.011 & 0.022 & 0.078 & 0.256 & 0.074 \\
& 2\% Inlier Trimmed Mean & \textbf{0.006} & 0.011 & 0.011 & 0.022 & 0.078 & 0.222 & 0.070 \\
& 3\% Inlier Trimmed Mean & \textbf{0.006} & 0.011 & 0.011 & 0.022 & 0.072 & 0.217 & 0.068 \\
& 4\% Inlier Trimmed Mean & \textbf{0.006} & 0.011 & 0.011 & 0.022 & 0.072 & 0.228 & 0.070 \\
& 5\% Inlier Trimmed Mean & \textbf{0.006} & 0.011 & 0.011 & 0.022 & 0.072 & 0.228 & 0.072 \\
& 10\% Inlier Trimmed Mean & \textbf{0.006} & 0.009 & 0.011 & 0.022 & 0.067 & 0.233 & 0.069 \\
& 25\% Inlier Trimmed Mean & 0.007 & 0.009 & 0.010 & 0.018 & 0.051 & 0.205 & 0.067 \\
& 50\% Inlier Trimmed Mean & 0.008 & 0.009 & \textbf{0.009} & 0.051 & 0.084 & 0.177 & 0.068 \\
& 75\% Inlier Trimmed Mean & 0.008 & 0.008 & 0.036 & 0.074 & 0.122 & 0.208 & 0.082 \\
\cmidrule(lr){2-9}
& 0.01 Quantile Distance Minimizer & \textbf{0.006} & 0.010 & 0.011 & \textbf{0.011} & \textbf{0.011} & 0.094 & 0.061 \\
& 0.02 Quantile Distance Minimizer & \textbf{0.006} & 0.011 & 0.011 & \textbf{0.011} & \textbf{0.011} & \textbf{0.072} & 0.059 \\
& 0.03 Quantile Distance Minimizer & \textbf{0.006} & 0.011 & 0.011 & \textbf{0.011} & \textbf{0.011} & \textbf{0.072} & 0.059 \\
& 0.04 Quantile Distance Minimizer & \textbf{0.006} & 0.009 & 0.011 & \textbf{0.011} & \textbf{0.011} & 0.083 & 0.057 \\
& 0.05 Quantile Distance Minimizer & \textbf{0.006} & \textbf{0.006} & 0.011 & \textbf{0.011} & \textbf{0.011} & \textbf{0.072} & 0.055 \\
& 0.1 Quantile Distance Minimizer & \textbf{0.006} & 0.007 & 0.011 & \textbf{0.011} & \textbf{0.011} & \textbf{0.072} & 0.056 \\
& 0.25 Quantile Distance Minimizer & \textbf{0.006} & 0.006 & 0.011 & \textbf{0.011} & 0.017 & 0.100 & \textbf{0.053} \\
& 0.5 Quantile Distance Minimizer & \textbf{0.006} & 0.008 & 0.011 & 0.022 & 0.078 & 0.217 & 0.069 \\
& 0.75 Quantile Distance Minimizer & 0.007 & 0.121 & 0.188 & 0.307 & 0.340 & 0.377 & 0.212 \\
\midrule
\multirow{21}{*}{\rotatebox[origin=c]{90}{Non-Metric Distance}} & Generalized Median & \textbf{0.000} & \textbf{0.000} & 0.004 & 0.040 & 0.062 & 0.104 & 0.035 \\
& Median of Means & \textbf{0.000} & 0.002 & 0.006 & 0.024 & 0.048 & 0.083 & 0.031 \\
& 0.5 Huber M-Estimator & \textbf{0.000} & \textbf{0.000} & \textbf{0.000} & \textbf{0.004} & 0.021 & 0.060 & 0.020 \\
& 1\% Inlier Trimmed Mean & \textbf{0.000} & \textbf{0.000} & 0.004 & 0.042 & 0.068 & 0.107 & 0.038 \\
& 2\% Inlier Trimmed Mean & \textbf{0.000} & \textbf{0.000} & 0.005 & 0.045 & 0.065 & 0.097 & 0.036 \\
& 3\% Inlier Trimmed Mean & \textbf{0.000} & \textbf{0.000} & 0.005 & 0.045 & 0.071 & 0.097 & 0.037 \\
& 4\% Inlier Trimmed Mean & \textbf{0.000} & \textbf{0.000} & 0.005 & 0.040 & 0.065 & 0.104 & 0.036 \\
& 5\% Inlier Trimmed Mean & \textbf{0.000} & \textbf{0.000} & 0.005 & 0.042 & 0.068 & 0.104 & 0.036 \\
& 10\% Inlier Trimmed Mean & \textbf{0.000} & \textbf{0.000} & 0.002 & 0.034 & 0.065 & 0.109 & 0.034 \\
& 25\% Inlier Trimmed Mean & \textbf{0.000} & \textbf{0.000} & 0.001 & 0.014 & 0.040 & 0.089 & 0.027 \\
& 50\% Inlier Trimmed Mean & \textbf{0.000} & \textbf{0.000} & 0.001 & 0.010 & 0.025 & 0.068 & 0.024 \\
& 75\% Inlier Trimmed Mean & \textbf{0.000} & \textbf{0.000} & 0.002 & 0.017 & 0.032 & 0.057 & 0.023 \\
\cmidrule(lr){2-9}
& 0.01 Quantile Distance Minimizer & \textbf{0.000} & 0.001 & 0.002 & 0.007 & \textbf{0.016} & 0.042 & 0.019 \\
& 0.02 Quantile Distance Minimizer & \textbf{0.000} & 0.001 & 0.002 & 0.007 & \textbf{0.016} & 0.042 & \textbf{0.018} \\
& 0.03 Quantile Distance Minimizer & \textbf{0.000} & 0.001 & 0.002 & 0.008 & \textbf{0.016} & \textbf{0.038} & \textbf{0.018} \\
& 0.04 Quantile Distance Minimizer & \textbf{0.000} & 0.001 & 0.002 & 0.008 & \textbf{0.016} & 0.042 & 0.019 \\
& 0.05 Quantile Distance Minimizer & \textbf{0.000} & 0.001 & 0.002 & 0.008 & 0.017 & 0.039 & \textbf{0.018} \\
& 0.1 Quantile Distance Minimizer & \textbf{0.000} & 0.001 & 0.002 & 0.010 & 0.019 & 0.047 & 0.020 \\
& 0.25 Quantile Distance Minimizer & \textbf{0.000} & 0.001 & 0.004 & 0.016 & 0.032 & 0.063 & 0.024 \\
& 0.5 Quantile Distance Minimizer & \textbf{0.000} & 0.005 & 0.010 & 0.037 & 0.061 & 0.099 & 0.037 \\
& 0.75 Quantile Distance Minimizer & \textbf{0.000} & 0.013 & 0.022 & 0.064 & 0.099 & 0.129 & 0.050 \\
\bottomrule
\end{tabular}
\end{table*}

\begin{table*}[ht]
\caption{Detailed results for the u373 dataset.}
\label{appendix-tab:details-u373}
\footnotesize
\begin{tabular}{l|lllllll|l}
\toprule
& & 0/14 & 4/14 & 7/14 & 10/14 & 11/14 & 12/14 & $\mathcal{A}_{error}$ \\
\midrule
\multirow{21}{*}{\rotatebox[origin=c]{90}{Metric Distance}} & Generalized Median & \textbf{0.006} & \textbf{0.006} & \textbf{0.006} & 0.017 & 0.056 & 0.222 & 0.066 \\
& Median of Means & \textbf{0.006} & 0.035 & 0.071 & 0.150 & 0.216 & 0.281 & 0.123 \\
& 0.5 Huber M-Estimator & 0.006 & 0.006 & 0.007 & 0.012 & 0.043 & 0.201 & 0.061 \\
& 1\% Inlier Trimmed Mean & \textbf{0.006} & \textbf{0.006} & \textbf{0.006} & 0.017 & 0.061 & 0.217 & 0.064 \\
& 2\% Inlier Trimmed Mean & \textbf{0.006} & \textbf{0.006} & \textbf{0.006} & 0.017 & 0.061 & 0.228 & 0.066 \\
& 3\% Inlier Trimmed Mean & \textbf{0.006} & \textbf{0.006} & \textbf{0.006} & 0.017 & 0.056 & 0.228 & 0.064 \\
& 4\% Inlier Trimmed Mean & \textbf{0.006} & \textbf{0.006} & \textbf{0.006} & 0.017 & 0.050 & 0.228 & 0.065 \\
& 5\% Inlier Trimmed Mean & \textbf{0.006} & \textbf{0.006} & \textbf{0.006} & 0.017 & 0.050 & 0.222 & 0.064 \\
& 10\% Inlier Trimmed Mean & \textbf{0.006} & \textbf{0.006} & \textbf{0.006} & 0.017 & 0.044 & 0.217 & 0.064 \\
& 25\% Inlier Trimmed Mean & \textbf{0.006} & \textbf{0.006} & 0.007 & 0.011 & 0.049 & 0.201 & 0.063 \\
& 50\% Inlier Trimmed Mean & 0.006 & 0.006 & 0.006 & 0.043 & 0.079 & 0.186 & 0.067 \\
& 75\% Inlier Trimmed Mean & 0.006 & 0.006 & 0.031 & 0.069 & 0.108 & 0.218 & 0.080 \\
\cmidrule(lr){2-9}
& 0.01 Quantile Distance Minimizer & \textbf{0.006} & \textbf{0.006} & \textbf{0.006} & \textbf{0.006} & \textbf{0.011} & 0.056 & 0.055 \\
& 0.02 Quantile Distance Minimizer & \textbf{0.006} & \textbf{0.006} & \textbf{0.006} & \textbf{0.006} & \textbf{0.011} & 0.056 & 0.056 \\
& 0.03 Quantile Distance Minimizer & \textbf{0.006} & \textbf{0.006} & \textbf{0.006} & 0.006 & \textbf{0.011} & 0.050 & 0.054 \\
& 0.04 Quantile Distance Minimizer & \textbf{0.006} & \textbf{0.006} & \textbf{0.006} & \textbf{0.006} & \textbf{0.011} & 0.044 & 0.052 \\
& 0.05 Quantile Distance Minimizer & \textbf{0.006} & \textbf{0.006} & \textbf{0.006} & \textbf{0.006} & \textbf{0.011} & \textbf{0.039} & 0.053 \\
& 0.1 Quantile Distance Minimizer & \textbf{0.006} & \textbf{0.006} & \textbf{0.006} & \textbf{0.006} & \textbf{0.011} & 0.061 & 0.052 \\
& 0.25 Quantile Distance Minimizer & \textbf{0.006} & \textbf{0.006} & \textbf{0.006} & 0.006 & \textbf{0.011} & 0.089 & \textbf{0.051} \\
& 0.5 Quantile Distance Minimizer & \textbf{0.006} & \textbf{0.006} & \textbf{0.006} & 0.017 & 0.061 & 0.222 & 0.066 \\
& 0.75 Quantile Distance Minimizer & \textbf{0.006} & 0.125 & 0.189 & 0.295 & 0.332 & 0.369 & 0.209 \\
\midrule
\multirow{21}{*}{\rotatebox[origin=c]{90}{Non-Metric Distance}} & Generalized Median & \textbf{0.000} & \textbf{0.000} & 0.004 & 0.038 & 0.065 & 0.104 & 0.035 \\
& Median of Means & \textbf{0.000} & 0.001 & 0.005 & 0.022 & 0.045 & 0.071 & 0.030 \\
& 0.5 Huber M-Estimator & \textbf{0.000} & \textbf{0.000} & \textbf{0.000} & \textbf{0.002} & 0.019 & 0.060 & 0.020 \\
& 1\% Inlier Trimmed Mean & \textbf{0.000} & \textbf{0.000} & 0.003 & 0.038 & 0.065 & 0.100 & 0.034 \\
& 2\% Inlier Trimmed Mean & \textbf{0.000} & \textbf{0.000} & 0.004 & 0.038 & 0.068 & 0.097 & 0.034 \\
& 3\% Inlier Trimmed Mean & \textbf{0.000} & \textbf{0.000} & 0.004 & 0.040 & 0.065 & 0.100 & 0.036 \\
& 4\% Inlier Trimmed Mean & \textbf{0.000} & \textbf{0.000} & 0.004 & 0.040 & 0.062 & 0.097 & 0.035 \\
& 5\% Inlier Trimmed Mean & \textbf{0.000} & \textbf{0.000} & 0.003 & 0.040 & 0.062 & 0.100 & 0.036 \\
& 10\% Inlier Trimmed Mean & \textbf{0.000} & \textbf{0.000} & 0.001 & 0.029 & 0.062 & 0.099 & 0.033 \\
& 25\% Inlier Trimmed Mean & \textbf{0.000} & \textbf{0.000} & 0.001 & 0.013 & 0.036 & 0.084 & 0.028 \\
& 50\% Inlier Trimmed Mean & \textbf{0.000} & \textbf{0.000} & \textbf{0.000} & 0.010 & 0.026 & 0.060 & 0.022 \\
& 75\% Inlier Trimmed Mean & \textbf{0.000} & \textbf{0.000} & 0.002 & 0.016 & 0.031 & 0.066 & 0.023 \\
\cmidrule(lr){2-9}
& 0.01 Quantile Distance Minimizer & \textbf{0.000} & \textbf{0.000} & 0.001 & 0.007 & 0.015 & 0.040 & \textbf{0.017} \\
& 0.02 Quantile Distance Minimizer & \textbf{0.000} & 0.001 & 0.002 & 0.007 & 0.015 & 0.038 & 0.018 \\
& 0.03 Quantile Distance Minimizer & \textbf{0.000} & 0.001 & 0.002 & 0.007 & \textbf{0.014} & 0.040 & \textbf{0.017} \\
& 0.04 Quantile Distance Minimizer & \textbf{0.000} & 0.001 & 0.002 & 0.007 & 0.016 & \textbf{0.037} & 0.018 \\
& 0.05 Quantile Distance Minimizer & \textbf{0.000} & \textbf{0.000} & 0.002 & 0.008 & 0.016 & 0.040 & 0.018 \\
& 0.1 Quantile Distance Minimizer & \textbf{0.000} & 0.001 & 0.002 & 0.009 & 0.017 & 0.040 & 0.019 \\
& 0.25 Quantile Distance Minimizer & \textbf{0.000} & 0.001 & 0.004 & 0.015 & 0.029 & 0.059 & 0.023 \\
& 0.5 Quantile Distance Minimizer & \textbf{0.000} & 0.004 & 0.009 & 0.040 & 0.063 & 0.097 & 0.037 \\
& 0.75 Quantile Distance Minimizer & \textbf{0.000} & 0.011 & 0.020 & 0.070 & 0.093 & 0.122 & 0.049 \\
\bottomrule
\end{tabular}
\end{table*}

\FloatBarrier
\section{Detailed results for temperature parameter $T$ depending on distance normalization}
\label{appendix:details-temperature}

Table~\ref{appendix-tab:temperature-vectors} and \ref{appendix-tab:temperature-rotations} show the detailed results of varying normalization methods and temperature parameters in terms of $A_{error}$.
As can be seen for the synthetic datasets, the best temperature parameter is nearly independent of the chosen $r$ between $10$ and $30$. For $r=0.5$, the optimization becomes symmetric, removing the influence of the temperature paramter $T$.
For large $r$, the optimal parameter trends towards $0$ for large $r$. This is caused by the quantile for large $r$ necessarily being realized by outliers. Compared to the ground truth, a small $T$ equalizes the influence of in- and outliers, leading to a result that is closer to the original inlier set instead of lying solely in the outlier cluster. Therefore, the quantile computation becomes a weighted average.

In the case of the TTA datasets nih3t3 and u373, the optimal $T$ is less pronounced, with the optimal $T$ begin in the range of 0.2 to 5.0 depending on $r$, with the median best at $5.0$. Again, a high $r$ favours a $T$ towards 0.
The $r=0.5$ is less stable across $T$ as in the synthetic case. This is caused by the low, even number of objects, leading among other effects to the interval between the 7th and 8th object minimizing the result, causing a larger possible range of results. In the synthetic case with 100 objects each, this interval becomes smaller and due to the large number of summands, the minimization more stable.
Note that in all cases, the optimal $T$ is relatively stable with only minor differences for most $r$.

\begin{table*}[ht]
\caption{$\mathcal{A}_{error}$ in the vector dataset.}
\label{appendix-tab:temperature-vectors}
\scriptsize
\begin{tabular}{l|llllllllllllll}
\toprule
& Method \textbackslash{} $T$ & 0.01 & 0.03 & 0.05 & 0.1 & 0.2 & 0.5 & 1.0 & 2.0 & 5.0 & 10.0 & 15.0 & 20.0 & 30.0 \\
\midrule
\multirow{9}{*}{\rotatebox[origin=c]{90}{Metric Distance}} & 0.01 Quantile Distance Minimizer & 0.380 & 0.379 & 0.379 & 0.380 & 0.383 & 0.390 & 0.292 & 0.296 & 0.071 & \textbf{0.004} & \textbf{0.004} & 0.005 & 0.689 \\
& 0.02 Quantile Distance Minimizer & 0.380 & 0.379 & 0.379 & 0.380 & 0.383 & 0.390 & 0.292 & 0.295 & 0.071 & \textbf{0.004} & \textbf{0.004} & 0.005 & 0.689 \\
& 0.03 Quantile Distance Minimizer & 0.380 & 0.379 & 0.379 & 0.380 & 0.383 & 0.390 & 0.292 & 0.295 & 0.071 & \textbf{0.004} & \textbf{0.004} & 0.005 & 0.688 \\
& 0.04 Quantile Distance Minimizer & 0.380 & 0.379 & 0.379 & 0.380 & 0.383 & 0.390 & 0.292 & 0.295 & 0.071 & \textbf{0.004} & \textbf{0.004} & \textbf{0.004} & 0.679 \\
& 0.05 Quantile Distance Minimizer & 0.380 & 0.379 & 0.379 & 0.380 & 0.383 & 0.390 & 0.292 & 0.295 & 0.071 & \textbf{0.004} & \textbf{0.004} & \textbf{0.004} & 0.628 \\
& 0.1 Quantile Distance Minimizer & 0.381 & 0.380 & 0.379 & 0.380 & 0.382 & 0.388 & 0.344 & 0.294 & 0.138 & \textbf{0.004} & \textbf{0.004} & \textbf{0.004} & 0.216 \\
& 0.25 Quantile Distance Minimizer & 0.381 & 0.380 & 0.380 & 0.379 & 0.380 & 0.385 & 0.391 & 0.292 & 0.296 & 0.071 & \textbf{0.004} & \textbf{0.004} & \textbf{0.004} \\
& 0.5 Quantile Distance Minimizer & \textbf{0.382} & \textbf{0.382} & \textbf{0.382} & \textbf{0.382} & \textbf{0.382} & \textbf{0.382} & \textbf{0.382} & \textbf{0.382} & \textbf{0.382} & \textbf{0.382} & \textbf{0.382} & \textbf{0.382} & \textbf{0.382} \\
& 0.75 Quantile Distance Minimizer & \textbf{0.383} & 0.388 & 0.393 & 0.399 & 0.404 & 0.406 & 0.417 & 0.437 & 0.463 & 0.467 & 0.471 & 0.476 & 0.485 \\
\midrule
\multirow{9}{*}{\rotatebox[origin=c]{90}{Non-Metric Distance}} & 0.01 Quantile Distance Minimizer & 0.277 & 0.278 & 0.278 & 0.280 & 0.283 & 0.296 & 0.313 & 0.321 & 0.145 & \textbf{0.000} & \textbf{0.000} & \textbf{0.000} & \textbf{0.000} \\
& 0.02 Quantile Distance Minimizer & 0.277 & 0.278 & 0.278 & 0.280 & 0.283 & 0.295 & 0.313 & 0.320 & 0.146 & \textbf{0.000} & \textbf{0.000} & \textbf{0.000} & \textbf{0.000} \\
& 0.03 Quantile Distance Minimizer & 0.277 & 0.278 & 0.278 & 0.280 & 0.283 & 0.295 & 0.313 & 0.319 & 0.146 & \textbf{0.000} & \textbf{0.000} & \textbf{0.000} & \textbf{0.000} \\
& 0.04 Quantile Distance Minimizer & 0.277 & 0.278 & 0.278 & 0.280 & 0.283 & 0.294 & 0.312 & 0.319 & 0.228 & \textbf{0.000} & \textbf{0.000} & \textbf{0.000} & \textbf{0.000} \\
& 0.05 Quantile Distance Minimizer & 0.277 & 0.278 & 0.278 & 0.280 & 0.283 & 0.294 & 0.312 & 0.318 & 0.314 & 0.001 & \textbf{0.000} & \textbf{0.000} & \textbf{0.000} \\
& 0.1 Quantile Distance Minimizer & 0.277 & 0.277 & 0.278 & 0.279 & 0.282 & 0.292 & 0.309 & 0.312 & 0.318 & 0.029 & \textbf{0.000} & \textbf{0.000} & \textbf{0.000} \\
& 0.25 Quantile Distance Minimizer & 0.277 & 0.277 & 0.277 & 0.278 & 0.280 & 0.285 & 0.296 & 0.313 & 0.325 & 0.145 & 0.061 & \textbf{0.000} & \textbf{0.000} \\
& 0.5 Quantile Distance Minimizer & \textbf{0.277} & \textbf{0.277} & \textbf{0.277} & \textbf{0.277} & \textbf{0.277} & \textbf{0.277} & \textbf{0.277} & \textbf{0.277} & \textbf{0.277} & \textbf{0.277} & \textbf{0.277} & \textbf{0.277} & \textbf{0.277} \\
& 0.75 Quantile Distance Minimizer & 0.277 & 0.276 & 0.276 & 0.275 & 0.274 & 0.270 & 0.263 & 0.254 & 0.237 & 0.229 & \textbf{0.228} & 0.231 & 0.236 \\
\bottomrule
\end{tabular}
\end{table*}

\begin{table*}[ht]
\caption{$\mathcal{A}_{error}$ in the 3D rotations dataset.}
\label{appendix-tab:temperature-rotations}
\scriptsize
\begin{tabular}{l|llllllllllllll}
\toprule
& Method \textbackslash{} $T$ & 0.01 & 0.03 & 0.05 & 0.1 & 0.2 & 0.5 & 1.0 & 2.0 & 5.0 & 10.0 & 15.0 & 20.0 & 30.0 \\
\midrule
\multirow{9}{*}{\rotatebox[origin=c]{90}{Metric Distance}} & 0.01 Quantile Distance Minimizer & 0.024 & 0.023 & 0.023 & 0.023 & 0.022 & 0.022 & 0.018 & 0.017 & 0.013 & \textbf{0.011} & \textbf{0.011} & \textbf{0.011} & 0.265 \\
& 0.02 Quantile Distance Minimizer & 0.024 & 0.023 & 0.023 & 0.023 & 0.022 & 0.022 & 0.018 & 0.017 & 0.013 & \textbf{0.011} & \textbf{0.011} & \textbf{0.011} & 0.239 \\
& 0.03 Quantile Distance Minimizer & 0.024 & 0.023 & 0.023 & 0.023 & 0.022 & 0.022 & 0.018 & 0.017 & 0.013 & 0.011 & 0.011 & \textbf{0.008} & 0.166 \\
& 0.04 Quantile Distance Minimizer & 0.024 & 0.023 & 0.023 & 0.023 & 0.022 & 0.022 & 0.018 & 0.017 & 0.013 & 0.011 & 0.011 & \textbf{0.010} & 0.153 \\
& 0.05 Quantile Distance Minimizer & 0.024 & 0.023 & 0.023 & 0.023 & 0.022 & 0.022 & 0.019 & 0.017 & 0.013 & 0.011 & 0.011 & \textbf{0.010} & 0.122 \\
& 0.1 Quantile Distance Minimizer & 0.024 & 0.023 & 0.023 & 0.023 & 0.022 & 0.022 & 0.019 & 0.017 & 0.014 & \textbf{0.011} & 0.012 & \textbf{0.011} & 0.013 \\
& 0.25 Quantile Distance Minimizer & 0.024 & 0.023 & 0.023 & 0.023 & 0.023 & 0.022 & 0.022 & 0.018 & 0.016 & 0.013 & \textbf{0.011} & \textbf{0.011} & \textbf{0.011} \\
& 0.5 Quantile Distance Minimizer & \textbf{0.024} & \textbf{0.024} & \textbf{0.024} & \textbf{0.024} & \textbf{0.024} & \textbf{0.024} & \textbf{0.024} & \textbf{0.024} & \textbf{0.024} & \textbf{0.024} & \textbf{0.024} & \textbf{0.024} & \textbf{0.024} \\
& 0.75 Quantile Distance Minimizer & \textbf{0.024} & \textbf{0.024} & \textbf{0.024} & 0.025 & 0.025 & 0.029 & 0.032 & 0.036 & 0.076 & 0.155 & 0.210 & 0.255 & 0.287 \\
\midrule
\multirow{9}{*}{\rotatebox[origin=c]{90}{Non-Metric Distance}} & 0.01 Quantile Distance Minimizer & 0.014 & 0.014 & 0.014 & 0.013 & 0.013 & 0.012 & 0.010 & 0.008 & 0.006 & 0.005 & 0.005 & \textbf{0.004} & \textbf{0.004} \\
& 0.02 Quantile Distance Minimizer & 0.014 & 0.014 & 0.014 & 0.013 & 0.013 & 0.012 & 0.010 & 0.008 & 0.006 & 0.005 & 0.005 & 0.005 & \textbf{0.004} \\
& 0.03 Quantile Distance Minimizer & 0.014 & 0.014 & 0.014 & 0.013 & 0.013 & 0.012 & 0.010 & 0.008 & 0.006 & 0.005 & 0.005 & 0.005 & \textbf{0.004} \\
& 0.04 Quantile Distance Minimizer & 0.014 & 0.014 & 0.014 & 0.013 & 0.013 & 0.012 & 0.011 & 0.009 & 0.006 & 0.005 & 0.005 & 0.005 & \textbf{0.004} \\
& 0.05 Quantile Distance Minimizer & 0.014 & 0.014 & 0.014 & 0.014 & 0.013 & 0.012 & 0.010 & 0.009 & 0.006 & 0.005 & 0.005 & 0.005 & \textbf{0.004} \\
& 0.1 Quantile Distance Minimizer & 0.014 & 0.014 & 0.014 & 0.014 & 0.013 & 0.013 & 0.010 & 0.009 & 0.007 & \textbf{0.005} & \textbf{0.005} & \textbf{0.005} & \textbf{0.005} \\
& 0.25 Quantile Distance Minimizer & 0.014 & 0.014 & 0.014 & 0.014 & 0.013 & 0.013 & 0.012 & 0.010 & 0.008 & 0.006 & \textbf{0.005} & \textbf{0.005} & \textbf{0.005} \\
& 0.5 Quantile Distance Minimizer & \textbf{0.014} & \textbf{0.014} & \textbf{0.014} & \textbf{0.014} & \textbf{0.014} & \textbf{0.014} & \textbf{0.014} & \textbf{0.014} & \textbf{0.014} & \textbf{0.014} & \textbf{0.014} & \textbf{0.014} & \textbf{0.014} \\
& 0.75 Quantile Distance Minimizer & \textbf{0.014} & \textbf{0.014} & \textbf{0.014} & \textbf{0.014} & \textbf{0.014} & \textbf{0.014} & \textbf{0.014} & 0.015 & 0.017 & 0.023 & 0.029 & 0.040 & 0.065 \\
\bottomrule
\end{tabular}
\end{table*}

\begin{table*}[ht]
\caption{$\mathcal{A}_{error}$ in the nih3t3 dataset.}
\label{appendix-tab:temperature-nih3t3}
\scriptsize
\begin{tabular}{l|llllllllllllll}
\toprule
& Method \textbackslash{} $T$ & 0.01 & 0.03 & 0.05 & 0.1 & 0.2 & 0.5 & 1.0 & 2.0 & 5.0 & 10.0 & 15.0 & 20.0 & 30.0 \\
\midrule
\multirow{9}{*}{\rotatebox[origin=c]{90}{Metric Distance}} &  0.01 Quantile Distance Minimizer & 0.060 & 0.060 & 0.063 & 0.069 & 0.056 & 0.065 & \textbf{0.048} & 0.054 & 0.054 & 0.101 & 0.207 & 0.321 & 0.392 \\
& 0.02 Quantile Distance Minimizer & 0.069 & 0.056 & 0.060 & 0.063 & 0.057 & 0.057 & 0.060 & 0.048 & \textbf{0.047} & 0.089 & 0.196 & 0.319 & 0.399 \\
& 0.03 Quantile Distance Minimizer & 0.058 & 0.060 & 0.065 & 0.067 & 0.052 & 0.053 & 0.058 & \textbf{0.049} & 0.053 & 0.080 & 0.184 & 0.318 & 0.379 \\
& 0.04 Quantile Distance Minimizer & 0.066 & 0.063 & 0.072 & 0.065 & 0.061 & 0.063 & 0.066 & 0.058 & \textbf{0.056} & 0.082 & 0.218 & 0.292 & 0.414 \\
& 0.05 Quantile Distance Minimizer & 0.060 & 0.074 & 0.067 & 0.060 & 0.058 & 0.057 & 0.056 & 0.059 & \textbf{0.048} & 0.102 & 0.152 & 0.292 & 0.393 \\
& 0.1 Quantile Distance Minimizer & 0.061 & 0.057 & 0.063 & 0.054 & 0.058 & 0.063 & 0.055 & 0.057 & \textbf{0.043} & 0.069 & 0.114 & 0.217 & 0.339 \\
& 0.25 Quantile Distance Minimizer & 0.069 & 0.069 & 0.063 & 0.064 & 0.058 & 0.055 & 0.066 & 0.056 & 0.063 & \textbf{0.047} & 0.067 & 0.099 & 0.155 \\
& 0.5 Quantile Distance Minimizer & 0.060 & 0.069 & 0.061 & 0.080 & 0.065 & 0.067 & \textbf{0.054} & 0.067 & 0.067 & 0.064 & 0.063 & 0.064 & 0.074 \\
& 0.75 Quantile Distance Minimizer & 0.080 & 0.072 & 0.068 & 0.070 & \textbf{0.068} & 0.074 & 0.083 & 0.115 & 0.217 & 0.285 & 0.308 & 0.294 & 0.295 \\
\midrule
\multirow{9}{*}{\rotatebox[origin=c]{90}{Non-Metric Distance}} & 0.01 Quantile Distance Minimizer & 0.034 & 0.045 & 0.040 & 0.035 & 0.034 & 0.031 & 0.019 & 0.017 & \textbf{0.017} & 0.019 & 0.051 & 0.053 & 0.045 \\
& 0.02 Quantile Distance Minimizer & 0.035 & 0.042 & 0.036 & 0.031 & 0.036 & 0.029 & 0.029 & \textbf{0.018} & 0.024 & 0.022 & 0.039 & 0.047 & 0.049 \\
& 0.03 Quantile Distance Minimizer & 0.036 & 0.038 & 0.035 & 0.031 & 0.033 & 0.027 & 0.028 & \textbf{0.018} & 0.024 & 0.021 & 0.036 & 0.041 & 0.044 \\
& 0.04 Quantile Distance Minimizer & 0.042 & 0.043 & 0.039 & 0.037 & 0.036 & 0.033 & 0.026 & \textbf{0.014} & 0.015 & 0.029 & 0.041 & 0.044 & 0.054 \\
& 0.05 Quantile Distance Minimizer & 0.037 & 0.039 & 0.038 & 0.038 & 0.038 & 0.027 & 0.026 & 0.019 & \textbf{0.018} & 0.020 & 0.032 & 0.045 & 0.057 \\
& 0.1 Quantile Distance Minimizer & 0.041 & 0.039 & 0.036 & 0.033 & 0.042 & 0.026 & 0.027 & \textbf{0.016} & 0.016 & 0.024 & 0.025 & 0.049 & 0.049 \\
& 0.25 Quantile Distance Minimizer & 0.039 & 0.042 & 0.036 & 0.035 & 0.033 & 0.039 & 0.033 & 0.024 & 0.021 & \textbf{0.017} & 0.025 & 0.031 & 0.030 \\
& 0.5 Quantile Distance Minimizer & 0.039 & 0.033 & 0.039 & 0.044 & 0.039 & 0.040 & 0.043 & \textbf{0.033} & 0.039 & 0.035 & 0.040 & 0.037 & 0.034 \\
& 0.75 Quantile Distance Minimizer & 0.036 & 0.037 & 0.041 & \textbf{0.035} & 0.037 & 0.040 & 0.043 & 0.046 & 0.069 & 0.088 & 0.100 & 0.093 & 0.112 \\
\bottomrule
\end{tabular}
\end{table*}

\begin{table*}[ht]
\caption{$\mathcal{A}_{error}$ in the u373 dataset.}
\label{appendix-tab:temperature-u373}
\scriptsize
\begin{tabular}{l|llllllllllllll}
\toprule
& Method \textbackslash{} $T$ & 0.01 & 0.03 & 0.05 & 0.1 & 0.2 & 0.5 & 1.0 & 2.0 & 5.0 & 10.0 & 15.0 & 20.0 & 30.0 \\
\midrule
\multirow{9}{*}{\rotatebox[origin=c]{90}{Metric Distance}} & 0.01 Quantile Distance Minimizer & \textbf{0.050} & 0.058 & 0.060 & 0.067 & 0.065 & 0.053 & 0.060 & 0.053 & 0.054 & 0.104 & 0.193 & 0.313 & 0.404 \\
& 0.02 Quantile Distance Minimizer & 0.057 & 0.064 & 0.061 & 0.070 & \textbf{0.049} & 0.051 & 0.059 & 0.061 & 0.062 & 0.102 & 0.199 & 0.289 & 0.426 \\
& 0.03 Quantile Distance Minimizer & 0.066 & 0.059 & 0.057 & 0.054 & 0.064 & 0.066 & 0.056 & 0.054 & \textbf{0.052} & 0.079 & 0.197 & 0.326 & 0.399 \\
& 0.04 Quantile Distance Minimizer & 0.058 & 0.063 & 0.066 & 0.069 & 0.055 & \textbf{0.048} & 0.050 & 0.065 & 0.057 & 0.100 & 0.152 & 0.209 & 0.418 \\
& 0.05 Quantile Distance Minimizer & 0.061 & 0.064 & 0.070 & 0.056 & 0.061 & 0.060 & \textbf{0.052} & 0.058 & 0.057 & 0.097 & 0.143 & 0.309 & 0.334 \\
& 0.1 Quantile Distance Minimizer & 0.066 & 0.057 & 0.054 & 0.064 & 0.046 & 0.058 & 0.062 & 0.058 & \textbf{0.045} & 0.082 & 0.112 & 0.225 & 0.332 \\
& 0.25 Quantile Distance Minimizer & 0.063 & 0.070 & 0.060 & 0.060 & 0.066 & 0.063 & 0.059 & \textbf{0.049} & 0.053 & 0.060 & 0.061 & 0.102 & 0.205 \\
& 0.5 Quantile Distance Minimizer & \textbf{0.054} & 0.069 & 0.074 & 0.065 & 0.067 & 0.069 & 0.059 & 0.068 & 0.075 & 0.069 & 0.072 & 0.066 & 0.068 \\
& 0.75 Quantile Distance Minimizer & 0.067 & 0.069 & \textbf{0.061} & 0.070 & 0.074 & 0.072 & 0.085 & 0.115 & 0.201 & 0.284 & 0.283 & 0.296 & 0.292 \\
\midrule
\multirow{9}{*}{\rotatebox[origin=c]{90}{Non-Metric Distance}} & 0.01 Quantile Distance Minimizer & 0.034 & 0.037 & 0.034 & 0.034 & 0.031 & 0.030 & 0.021 & 0.016 & \textbf{0.013} & 0.028 & 0.042 & 0.040 & 0.051 \\
& 0.02 Quantile Distance Minimizer & 0.032 & 0.038 & 0.032 & 0.034 & 0.037 & 0.029 & 0.024 & 0.017 & \textbf{0.012} & 0.025 & 0.034 & 0.025 & 0.055 \\
& 0.03 Quantile Distance Minimizer & 0.038 & 0.033 & 0.034 & 0.037 & 0.040 & 0.033 & 0.030 & \textbf{0.016} & 0.016 & 0.027 & 0.040 & 0.037 & 0.055 \\
& 0.04 Quantile Distance Minimizer & 0.034 & 0.039 & 0.038 & 0.034 & 0.031 & 0.032 & 0.025 & 0.019 & \textbf{0.012} & 0.026 & 0.025 & 0.032 & 0.046 \\
& 0.05 Quantile Distance Minimizer & 0.035 & 0.038 & 0.040 & 0.035 & 0.035 & 0.034 & 0.024 & \textbf{0.017} & 0.021 & 0.023 & 0.042 & 0.037 & 0.047 \\
& 0.1 Quantile Distance Minimizer & 0.037 & 0.041 & 0.039 & 0.036 & 0.032 & 0.034 & 0.027 & \textbf{0.017} & 0.017 & 0.026 & 0.019 & 0.021 & 0.047 \\
& 0.25 Quantile Distance Minimizer & 0.040 & 0.038 & 0.042 & 0.041 & 0.032 & 0.031 & 0.028 & 0.022 & \textbf{0.013} & 0.018 & 0.014 & 0.027 & 0.030 \\
& 0.5 Quantile Distance Minimizer & 0.035 & 0.036 & 0.036 & 0.034 & 0.035 & 0.030 & 0.034 & 0.036 & 0.031 & 0.036 & 0.032 & \textbf{0.030} & 0.034 \\
& 0.75 Quantile Distance Minimizer & 0.040 & \textbf{0.032} & 0.038 & 0.034 & 0.042 & 0.039 & 0.040 & 0.051 & 0.064 & 0.079 & 0.095 & 0.104 & 0.098 \\
\bottomrule
\end{tabular}
\end{table*}

\end{document}